\documentclass{article}

\usepackage{microtype}
\usepackage{graphicx}
\usepackage{booktabs}
\usepackage{hyperref}

\usepackage[preprint]{icml2027}
\usepackage{amsmath}
\usepackage{amssymb}
\usepackage{mathtools}
\usepackage{amsthm}
\usepackage{tikz}
\usetikzlibrary{arrows.meta,shapes.geometric}
\definecolor{breedred}{HTML}{C0392B}
\definecolor{diffblue}{RGB}{40,90,150}
\usepackage{multirow}
\usepackage[capitalize,noabbrev]{cleveref}

\theoremstyle{plain}
\newtheorem{proposition}{Proposition}
\theoremstyle{remark}

\newcommand{\D}{\mathcal{D}}

\newcommand{\E}{\mathbb{E}}
\newcommand{\KL}{\mathrm{KL}}
\newcommand{\N}{\mathcal{N}}
\icmltitlerunning{Evolution Strategies in Place of Diffusion Generate Tabular Data in CPU Seconds}

\usepackage{float}
\usepackage{placeins}
\usepackage{enumitem}
\makeatletter\@secpenalty=0\makeatother

\begin{document}

\twocolumn[
  \icmltitle{Evolution Strategies in Place of Diffusion\\ Generate Tabular Data in CPU Seconds}
  \icmlsetsymbol{equal}{*}
  \begin{icmlauthorlist}
    \icmlauthor{Nguyen Viet Tuan Kiet}{vin}
    \icmlauthor{Tran Cong Dao}{usyd}
    \icmlauthor{Huynh Thi Thanh Binh}{hust}
  \end{icmlauthorlist}
  \icmlaffiliation{vin}{VinUniversity, Hanoi, Vietnam}
  \icmlaffiliation{usyd}{The University of Sydney, Sydney, Australia}
  \icmlaffiliation{hust}{Hanoi University of Science and Technology, Hanoi, Vietnam}
  \icmlcorrespondingauthor{Nguyen Viet Tuan Kiet}{kiet.nvt2@vinuni.edu.vn}
  \icmlcorrespondingauthor{Huynh Thi Thanh Binh}{binhht@soict.hust.edu.vn}
  \icmlkeywords{evolution strategies, diffusion models, tabular data generation}
  \vskip 0.3in
]

\printAffiliationsAndNotice{}

\begin{abstract}
Diffusion models now generate tables of impressive quality, but they train a neural network on every noise level for hours and denoise each row over many steps. Since this process is known to be an evolutionary algorithm, we ask the converse question: can an evolution strategy stand in for reverse diffusion as a generator of data? The obstacle is that evolution needs a fitness function, while data offers only samples. We show that a reverse step is selection by a density ratio, and that on the noise ladder of masked diffusion it becomes a tournament among siblings that differ in one column, whose error does not depend on the width of the table. The same fitness identifies a real row among kin built from similar rows, so it is learned once from the training table, before any population exists. The resulting method, BREED, grows every row gene by gene with boosted-tree critics as fitness and trains no generator. On seven standard benchmark tables with their official evaluation, BREED has lower column-shape and pair-trend error than six published generators on every table and a detection score of 1.0000, after fitting for 4 to 36 seconds on a single Apple M4 CPU.

\end{abstract}

\section{Introduction}
\label{sec:intro}

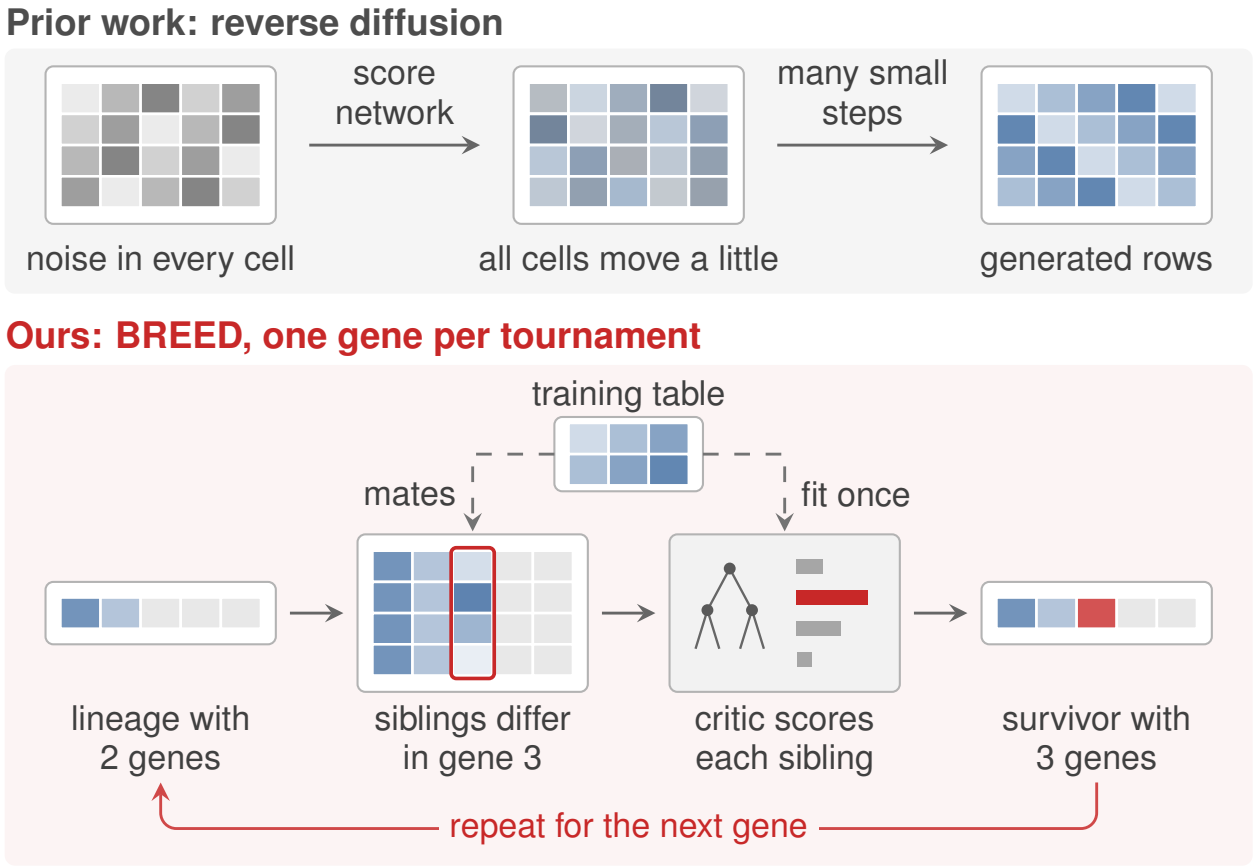
\begin{figure}[t]
\centering
\resizebox{\columnwidth}{!}{\begin{tikzpicture}[x=1cm,y=1cm,font=\sffamily\fontsize{6.5}{7.5}\selectfont,>=stealth]%
\definecolor{ours}{RGB}{200,40,40}%
\definecolor{val}{RGB}{40,90,150}%
\tikzset{cell/.style={draw=white,line width=0.5pt,minimum width=0.27cm,minimum height=0.21cm,inner sep=0pt},
         hid/.style={cell,fill=black!9},
         lab/.style={text=black!75,align=center,inner sep=1pt},
         lab1/.style={text=black!75,inner sep=1pt,text height=1.5ex,text depth=0.5ex},
         head/.style={anchor=west,inner sep=0pt,font=\sffamily\fontsize{7}{8}\selectfont\bfseries},
         arr/.style={->,line width=0.55pt,black!60},
         card/.style={draw=black!30,line width=0.4pt,rounded corners=1.5pt,fill=white,minimum width=1.55cm}}%
\node[head,text=black!70] at (0,4.33) {Prior work: reverse diffusion};%
\fill[black!4,rounded corners=2pt] (0,2.5) rectangle (8.4,4.15);%
\def\ty{3.5}%
\foreach \t/\xc/\sh in {0/1.05/100,1/4.2/50,2/7.35/0}{%
  \node[card,minimum height=1.06cm] at (\xc,\ty) {};%
  \foreach \r in {0,1,2,3}{%
    \foreach \c in {0,1,2,3,4}{%
      \pgfmathtruncatemacro{\v}{mod(\r*7+\c*13,4)*17+22}%
      \pgfmathtruncatemacro{\n}{mod(\r*11+\c*7+\t*3,5)*10+8}%
      \ifnum\sh=0
        \node[cell,fill=val!\v] at (\xc-0.54+\c*0.27,\ty+0.315-\r*0.21) {};%
      \else\ifnum\sh=100
        \node[cell,fill=black!\n] at (\xc-0.54+\c*0.27,\ty+0.315-\r*0.21) {};%
      \else
        \node[cell,fill=black!\n] at (\xc-0.54+\c*0.27,\ty+0.315-\r*0.21) {};%
        \node[cell,fill=val!\v,fill opacity=0.5] at (\xc-0.54+\c*0.27,\ty+0.315-\r*0.21) {};%
      \fi\fi
    }%
  }%
}%
\node[lab1] at (1.05,2.74) {noise in every cell};%
\node[lab1] at (4.2,2.74) {all cells move a little};%
\node[lab1] at (7.35,2.74) {generated rows};%
\draw[arr] (2.05,\ty) -- (3.2,\ty) node[midway,above=1.5pt,lab] {score\\network\vphantom{p}};%
\draw[arr] (5.2,\ty) -- (6.35,\ty) node[midway,above=1.5pt,lab] {many small\\steps};%
\node[head,text=ours] at (0,2.2) {Ours: BREED, one gene per tournament};%
\fill[ours!5,rounded corners=2pt] (0,-1.35) rectangle (8.4,2.02);%
\def\by{0.35}%
\node[card,minimum width=1.0cm,minimum height=0.5cm] (tt) at (4.2,1.42) {};%
\foreach \r in {0,1}{\foreach \c in {0,1,2}{%
  \pgfmathtruncatemacro{\v}{mod(\r*5+\c*9,4)*17+22}%
  \node[cell,fill=val!\v] at (3.93+\c*0.27,1.525-\r*0.21) {};}}%
\node[lab1] at (4.2,1.83) {training table};%
\draw[arr,dashed,black!55] (3.7,1.42) -- (3.15,1.42) -- (3.15,\by+0.55);%
\draw[arr,dashed,black!55] (4.7,1.42) -- (5.25,1.42) -- (5.25,\by+0.55);%
\node[lab,anchor=east] at (3.08,1.15) {mates};%
\node[lab,anchor=west] at (5.32,1.15) {fit once};%
\node[card,minimum height=0.42cm] at (1.05,\by) {};%
\foreach \c/\f in {0/65,1/35}{\node[cell,fill=val!\f] at (0.51+\c*0.27,\by) {};}%
\foreach \c in {2,3,4}{\node[hid] at (0.51+\c*0.27,\by) {};}%
\node[lab] at (1.05,\by-0.86) {lineage with\\2 genes};%
\node[card,minimum height=1.06cm] at (3.15,\by) {};%
\foreach \s/\f in {0/20,1/75,2/45,3/10}{%
  \foreach \c/\g in {0/65,1/35}{\node[cell,fill=val!\g] at (2.61+\c*0.27,\by+0.315-\s*0.21) {};}%
  \node[cell,fill=val!\f] at (2.61+2*0.27,\by+0.315-\s*0.21) {};%
  \foreach \c in {3,4}{\node[hid] at (2.61+\c*0.27,\by+0.315-\s*0.21) {};}%
}%
\draw[ours,line width=0.7pt,rounded corners=1pt] (3.15-0.145,\by+0.44) rectangle (3.15+0.145,\by-0.44);%
\node[lab] at (3.15,\by-0.86) {siblings differ\\in gene 3};%
\node[card,fill=black!5,minimum height=1.06cm] at (5.25,\by) {};%
\draw[black!60,line width=0.45pt] (4.88,\by+0.3) -- (4.73,\by+0.02) (4.88,\by+0.3) -- (5.03,\by+0.02) (4.73,\by+0.02) -- (4.65,\by-0.24) (4.73,\by+0.02) -- (4.81,\by-0.24) (5.03,\by+0.02) -- (4.95,\by-0.24) (5.03,\by+0.02) -- (5.11,\by-0.24);%
\foreach \p in {(4.88,\by+0.3),(4.73,\by+0.02),(5.03,\by+0.02)}{\fill[black!65] \p circle (0.04);}%
\foreach \s/\w/\col in {0/0.18/black!35,1/0.48/ours,2/0.3/black!35,3/0.1/black!35}{%
  \fill[\col] (5.33,\by+0.265-\s*0.21) rectangle (5.33+\w,\by+0.365-\s*0.21);}%
\node[lab] at (5.25,\by-0.86) {critic scores\\each sibling};%
\node[card,minimum height=0.42cm] at (7.35,\by) {};%
\foreach \c/\f in {0/65,1/35}{\node[cell,fill=val!\f] at (6.81+\c*0.27,\by) {};}%
\node[cell,fill=ours!80] at (6.81+2*0.27,\by) {};%
\foreach \c in {3,4}{\node[hid] at (6.81+\c*0.27,\by) {};}%
\node[lab] at (7.35,\by-0.86) {survivor with\\3 genes};%
\draw[arr] (1.92,\by) -- (2.28,\by);%
\draw[arr] (4.02,\by) -- (4.38,\by);%
\draw[arr] (6.12,\by) -- (6.48,\by);%
\draw[arr,ours!85,rounded corners=3pt] (7.35,\by-1.14) -- (7.35,-1.1) -- (1.05,-1.1) -- (1.05,\by-1.14);%
\node[lab,text=ours,fill=ours!5,inner sep=2pt] at (4.2,-1.1) {repeat for the next gene};%
\end{tikzpicture}%
}
\caption{Two ways from noise to a table. Diffusion (top) trains a score network on every noise level and moves all cells of a row through many small denoising steps. BREED (bottom) trains no generator. A lineage reveals one gene (column) per tournament: its siblings carry the same revealed genes and differ only in the candidate value of the next gene, taken from mates in the training table. A tree critic, trained once to make every real row win against its kin, gives each sibling a fitness (bars), and one sibling survives. Blue shades are cell values, light grey cells are hidden, and red marks the gene fixed by the tournament.}
\label{fig:one}
\end{figure}

Diffusion models have increasingly captured the attention of the AI community, becoming one of the most popular topics in generative modeling. We have seen them generate images, videos, text, speech, and so many other kinds of data. Tables are no exception: TabDDPM, TabSyn and TabDiff now produce rows that follow the columns and correlations of a real table remarkably well, and such rows are used to share data, to enlarge training sets and to test software \citep{kotelnikov2023tabddpm,zhang2024tabsyn,shi2025tabdiff}. With access to more computational resources, large research labs seem to be growing ever more excited about training ever larger and more complex models. We, on the other hand, have been reading through a rather different chapter of the AI textbook. In doing so, we take a closer look at the connection between diffusion models and a field that, in our modest opinion, receives far less attention than it deserves: evolutionary computation.

\citet{zhang2025diffusion} uncovered one such connection. They showed that diffusion models are, in fact, evolutionary algorithms: every denoising step selects fit individuals and mutates them. Their work then carried diffusion into optimization, where a fitness function is handed to us, and showed that the two fields share far more than a metaphor. We were curious about the other direction. Could an evolution strategy, with no neural network at all, take over the reverse process and generate data? There is a good reason why this has not been tried: evolution needs a fitness function, and a table gives us nothing but samples.

It turns out that the fitness was hiding in plain sight, inside the training table itself. A real table is a population that has already survived, and the judge that picks its rows out of their kin is exactly the fitness that a reverse step asks for (\cref{sec:view}). This observation gives BREED, an evolution strategy that generates tables without training a generator (\cref{fig:one}). Every row is a lineage that grows one column at a time through small tournaments, and a boosted-tree critic, fitted once in seconds on a CPU, decides who survives. No neural network is trained at any point, and no gradient is ever taken on the way.

The hard part was width. From pure noise, a fitness this sharp leaves no row worth keeping once a table has more than a dozen columns. The idea that rescued us comes from masked diffusion, where a noise level is simply the number of columns still hidden. Revealing one more column then becomes a tournament among siblings that differ in that column alone, so the critic never has to judge a whole row, however wide the table is.

On seven standard benchmark tables, scored with their official code, BREED gives the lowest shape and trend errors of six published generators on every table, and the benchmark's detector cannot tell its rows from real ones. Models trained on its rows are the best of all generators on Adult and Default. Each of its rows is a mosaic of many real rows rather than a copy of one, and sits about as close to the training rows as an unseen real row does. Fitting a table takes 4 to 36 seconds on an Apple M4 CPU, and at most two minutes on a 4-core cloud CPU, where the official training of a baseline takes 15 minutes to 19 hours.

We do not see BREED as the last word on tabular generation. We hope that it invites our community to look at the field from a slightly different angle. Strong results do not always call for enormous compute, and sometimes it pays to walk back to where a field started and ask whether its oldest tools, a population, a judge and selection, were enough all along.

Our contributions are as follows.
\begin{itemize}[topsep=5pt,itemsep=2pt,parsep=0pt,partopsep=0pt]
\item \textbf{Viewpoint.} We show that reverse diffusion is selection by a density ratio, and that this fitness can be learned once from the training table alone.
\item \textbf{Method.} We propose BREED, an evolution strategy that grows rows gene by gene with boosted-tree critics, fitted once in seconds and sampled many times, with every column marginal kept exact.
\item \textbf{Experiments.} On seven standard benchmark tables with their official evaluation and on five more tables, we compare BREED with six published generators on fidelity, detection, utility, privacy and compute, and we look inside the lineages to see what selection adds.
\end{itemize}
Code: \url{https://github.com/HaiAu2501/BREED}.

\section{Related Work}
\label{sec:rw}

\textbf{Generators for tabular data.} Diffusion leads tabular generation, in data space, in a latent space and with learned per-column schedules \citep{kotelnikov2023tabddpm,zhang2024tabsyn,shi2025tabdiff}. Recent work shows that simpler models come close: kernel densities around training rows \citep{alishahi2026tabkde}, probabilistic circuits \citep{scassola2026sobering} and boosted trees fitted per noise level or per column \citep{jolicoeur2024forest,mccarter2024unmasking}. All of them train a generator or place new rows around training rows. BREED trains no generator: its trees only judge the candidates that evolution proposes.

\textbf{Evolution, critics and diffusion.} Evolution has been joined with diffusion to optimize \citep{zhang2025diffusion,hartl2026hades}, and Private Evolution moves a population toward private data under a privacy-driven fitness \citep{lin2024pe}. Classifiers measure or correct the gap between a trained generator and data \citep{lopezpaz2017c2st,azadi2019drs,kim2023dg}. In BREED the density ratio is the fitness itself, the candidates come from the variation of an evolution strategy, and the critic only ranks siblings that differ in one column, which makes selection a sampler that competes with diffusion (more in \cref{app:rw}).

\section{Preliminaries}
\label{sec:prelim}

\textbf{Tables.} A table $\D=\{x_1,\dots,x_n\}$ holds $n$ rows drawn from an unknown distribution $p$. A row has $d$ numerical and $m$ categorical columns. We write a row as $x=(z,c)$, where $z\in\mathbb{R}^{d}$ holds the normal scores $z_j=\Phi^{-1}(\hat F_j(x_j))$ of the numerical columns, $\hat F_j$ is the empirical distribution function of column $j$, and $c$ holds the categorical codes. Every numerical column of $\D$ is then standard normal. The task is to output $\mu$ new rows that are distributed as $p$.

\textbf{Diffusion.} A diffusion model fixes a noising process,
\begin{equation}
z_t = a_t z_0 + \sigma_t \varepsilon, \qquad a_t^2+\sigma_t^2=1,\quad \varepsilon\sim\N(0,I),
\label{eq:forward}
\end{equation}
with marginals $p_t$ that run from $p_0=p$ to noise $p_T$ \citep{sohl2015,ho2020ddpm}. Generation runs it backwards. The reverse kernel between levels $s<t$ is
\begin{equation}
p(z_s \mid z_t) \;\propto\; p_s(z_s)\,\N\!\big(z_t;\, \tfrac{a_t}{a_s} z_s,\; \sigma_{t|s}^2 I\big),
\label{eq:reverse}
\end{equation}
and is approximated by a Gaussian whose mean uses the score $\nabla\log p_t$. A network learns the score for all $t$ by regression, and sampling takes $T$ network passes per row \citep{song2021sde}.

\textbf{Masked diffusion.} For discrete data the forward process can hide entries instead of adding Gaussian noise \citep{austin2021d3pm}. At level $k$ a row shows $k$ of its columns and the rest are masked; the reverse process reveals the hidden columns one at a time, each drawn from its conditional distribution given the columns already shown. With the columns in a fixed order, level $k$ holds the prefix $x_{1:k}$ and the reverse step draws
\begin{equation}
x_{k+1}\sim p(\,\cdot \mid x_{1:k}).
\label{eq:unmask}
\end{equation}

\textbf{Evolution strategies.} A $(\mu,\lambda)$ evolution strategy keeps $\mu$ parents. Each generation creates $\lambda$ offspring by recombining and mutating parents, scores the offspring with a fitness function, and keeps $\mu$ of them \citep{beyer2002es}. In the $(1,R)$ form every parent founds its own lineage, has $R$ offspring, and is replaced by one of them. The strategy uses fitness values only, never their gradients.

\textbf{Diffusion as evolution.} \citet{zhang2025diffusion} read \cref{eq:reverse} as evolution. With a fitness function $f$ and a population $\{x_i\}$, they estimate the denoised point as the average $\hat x_0=\sum_i w_i x_i$ with weights $w_i \propto f(x_i)\,\N(x_t; a_t x_i, \sigma_t^2 I)$, so each step moves an individual toward fit neighbours and adds noise. The mapping needs a given $f$. The next section removes this requirement.

\section{Denoising Is Selection}
\label{sec:view}

\textbf{The reverse step as selection.} \Cref{eq:reverse} is a product of two factors. The Gaussian factor says which points $z_s$ could have mutated into $z_t$. The factor $p_s(z_s)$ rewards points by the density of the next level, which is a fitness. For a whole population the same statement needs no Gaussian at all. Let $\tilde q$ be the distribution of the offspring and let $p\ll\tilde q$. If each offspring $y$ survives with probability proportional to
\begin{equation}
r(y) \;=\; \frac{p(y)}{\tilde q(y)},
\label{eq:ratio}
\end{equation}
the survivors are distributed as $p$. The only quantity needed is a scalar on the offspring, where diffusion learns a vector field on the whole space for every noise level.

\textbf{Fitness from a critic.} The ratio in \cref{eq:ratio} compares two sets of samples, the $n$ training rows and $\lambda$ offspring. A classifier $h$ trained with the logistic loss to separate the two sets has the Bayes-optimal logit $h^\star(y)=\log r(y)+\log(n/\lambda)$. The critic therefore turns samples into fitness, and any classifier will do, including one without gradients.

\textbf{One generation can jump.} The first result states that selection has no step-size limit.

\begin{proposition}[Jump]
\label{prop:jump}
Let $y_1,\dots,y_\lambda$ be independent draws from $\tilde q$ with $p\ll\tilde q$, and let $\hat p=\sum_i r(y_i)\,\delta_{y_i}/\sum_i r(y_i)$ be the selection distribution. For every test function $|f|\le 1$,
\begin{equation}
\E\big[(\hat p(f)-p(f))^2\big] \;\le\; \frac{4\,\big(1+\chi^2(p\,\|\,\tilde q)\big)}{\lambda}.
\end{equation}
\end{proposition}

\begin{proof}
This is the bound of \citet{agapiou2017is} for self-normalized importance sampling, with second moment $\E_{\tilde q}[r^2]=1+\chi^2(p\,\|\,\tilde q)$.
\end{proof}

The bound depends on how well the offspring cover the data and not on the distance between the two distributions. A Gaussian reverse step is accurate only when the step is small, which is why diffusion samplers need many steps and why their error bounds grow with the number of steps \citep{chen2023sampling}.

\textbf{The width wall.} The price of a jump is the term $\chi^2(p\,\|\,\tilde q)$. When the offspring are column noise, this term multiplies over groups of dependent columns, so the number of offspring needed for one jump grows exponentially with the width of the table. Evolving whole rows meets this wall at about twenty columns: the critic separates offspring from data almost perfectly and selection keeps a handful of rows.

\begin{figure}[t]
\centering
\resizebox{\linewidth}{!}{\input{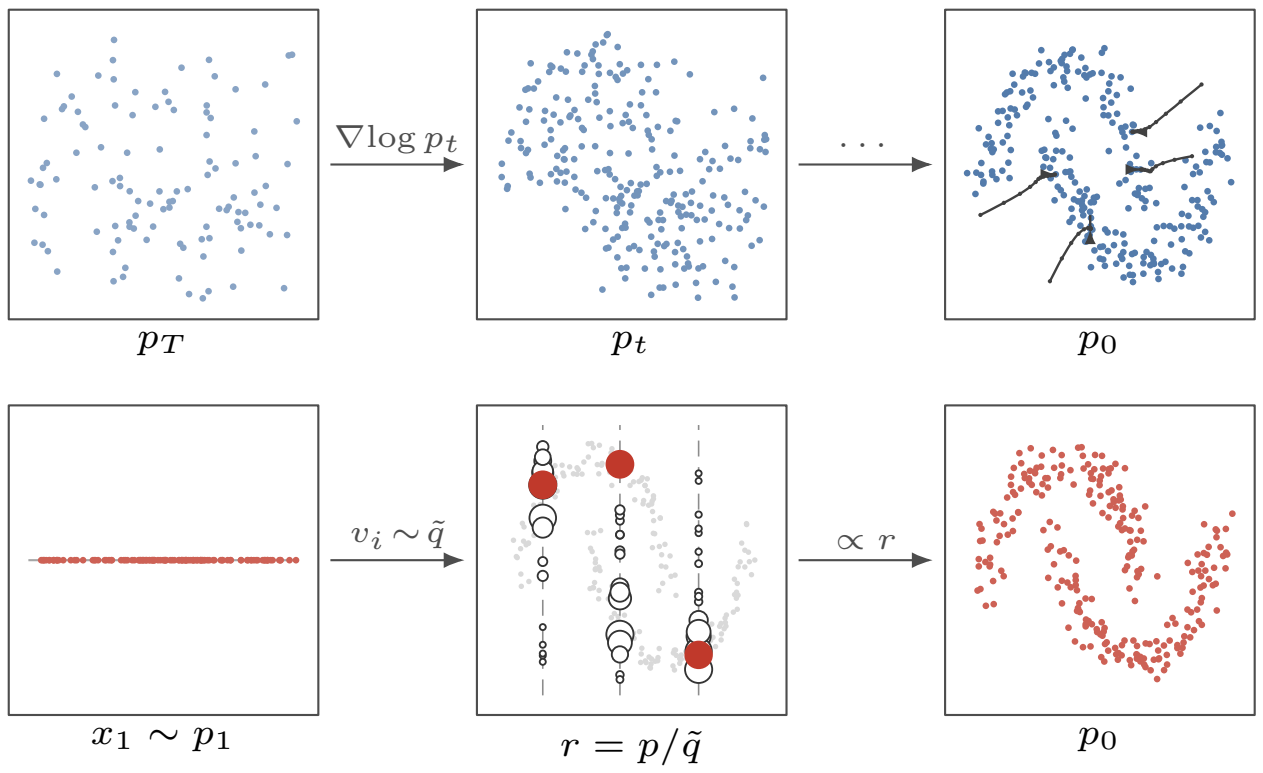}}
\caption{Two routes from noise to the same data. Diffusion (top) moves every point in many small steps along the score. BREED (bottom) draws $x_1$ from its marginal, gives each lineage $R$ siblings $v_i\sim\tilde q$ for $x_2$, and keeps one with probability $\propto r$ (circle area, survivor in red): one jump per gene.}
\label{fig:branches}
\end{figure}

\textbf{Genes as noise levels.} The masked ladder of \cref{eq:unmask} removes the wall. Let $p_k$ be the distribution of the first $k$ genes of a real row. A lineage with prefix $u=x_{1:k}$ has $R$ offspring that keep $u$ and carry candidate values $v_1,\dots,v_R$ for gene $k+1$, drawn from a proposal $q(\cdot\mid u)$. If the prefixes of the population follow $\pi_k$, the ratio between real rows and offspring, both cut to $k+1$ genes, is
\begin{equation}
\tilde r(u,v) \;=\; \frac{p_{k+1}(u,v)}{\pi_k(u)\,q(v\mid u)} \;=\; \frac{p_k(u)}{\pi_k(u)}\cdot\frac{p(v\mid u)}{q(v\mid u)}.
\label{eq:sib}
\end{equation}
The first factor is the same for all siblings of a lineage. \Cref{fig:branches} contrasts the two routes on a toy table of two numerical columns shaped as two moons.

\begin{proposition}[Sibling tournament]
\label{prop:sib}
Let a lineage with prefix $u$ choose one of its offspring $v_1,\dots,v_R\sim q(\cdot\mid u)$ with probability proportional to $e^{F(u,v_i)}$, where the fitness satisfies $F(u,v)=\log\tilde r(u,v)+g(u)+e(u,v)$ for an arbitrary function $g$ of the prefix and an error $|e|\le\delta$. Then
\begin{enumerate}
\setlength\itemsep{0pt}
\item the choice does not depend on $g$ or on the prefixes $\pi_k$;
\item the selection distribution $\hat p$ satisfies, for $|f|\le 1$,
\begin{equation}
\begin{aligned}
&\E\big[(\hat p(f)-p_\delta(f\mid u))^2\big]\\
&\qquad\le \frac{4\big(1+\chi^2(p_\delta(\cdot\mid u)\,\|\,q(\cdot\mid u))\big)}{R},
\end{aligned}
\end{equation}
where $p_\delta(v\mid u)\propto p(v\mid u)\,e^{e(u,v)}$ and $\KL\big(p(\cdot\mid u)\,\|\,p_\delta(\cdot\mid u)\big)\le 2\delta$.
\end{enumerate}
\end{proposition}

\begin{proof}
By \cref{eq:sib}, $F(u,v_i)=\log\frac{p(v_i\mid u)}{q(v_i\mid u)}+e(u,v_i)+c(u)$ with $c(u)=\log\frac{p_k(u)}{\pi_k(u)}+g(u)$, and a term shared by all siblings leaves the normalized weights unchanged, which gives the first claim. The weights are then proportional to $p_\delta(v_i\mid u)/q(v_i\mid u)$, and the second is \cref{prop:jump} applied to $p_\delta(\cdot\mid u)$ and $q(\cdot\mid u)$. For the last bound let $Z=\E_{p(\cdot\mid u)}[e^{e}]$; then $\KL(p\,\|\,p_\delta)=-\E_p[e]+\log Z\le 2\delta$.
\end{proof}

The proposition has three consequences. The jump is now between two distributions of one column, so its cost no longer grows with the width of the table; width enters only through the number of tournaments. Whatever the critic gets wrong about the revealed genes cannot change a tournament, and neither can a population whose prefixes have drifted from the data. Only the error on the new gene given the old ones remains, and a better proposal lowers the $\chi^2$ term directly. For a categorical gene with few values the proposal can list every value $v$ with its training frequency $\hat p_{k+1}(v)$ as prior weight, and the tournament is exact for any $R$.

\textbf{Real rows are survivors.} The fitness of \cref{prop:sib} still compares real rows with the offspring of a population, so it seems that it must be learned again whenever the population changes. The last result removes the population from learning. Take a real row with prefix $u$ and gene $x\sim p(\cdot\mid u)$, and place $x$ at a uniformly random position among $R-1$ values drawn from the proposal $q(\cdot\mid u)$. We call the resulting set $v_1,\dots,v_R$ the \emph{kin group} of the row.

\begin{proposition}[Survivors]
\label{prop:surv}
Let $r=p(\cdot\mid u)/q(\cdot\mid u)$.
\begin{enumerate}
\setlength\itemsep{0pt}
\item Given the kin group, the probability that member $a$ is the real gene is
\begin{equation}
\rho_a \;=\; \frac{r(v_a\mid u)}{\sum_{b=1}^{R} r(v_b\mid u)},
\label{eq:post}
\end{equation}
which is the rule by which the tournament of \cref{prop:sib} picks its winner.
\item The survivor likelihood
\begin{equation}
\mathcal L(F)\;=\;\E\Big[\log\frac{e^{F(u,x)}}{\sum_{b=1}^{R}e^{F(u,v_b)}}\Big]
\label{eq:surv}
\end{equation}
is maximal if and only if $F(u,v)=\log r(v\mid u)+g(u)$ for some function $g$ of the prefix, almost surely.
\end{enumerate}
\end{proposition}

\begin{proof}
The joint density of the group with the real gene at position $a$ is $\frac1R\,p(v_a\mid u)\prod_{b\ne a}q(v_b\mid u)$, and Bayes' rule gives \cref{eq:post}. Let $\sigma_a(F)$ be the softmax of $F(u,v_1),\dots,F(u,v_R)$. Then $\mathcal L(F)=\E\big[\sum_a\rho_a\log\sigma_a(F)\big]$, which equals a constant minus $\E[\KL(\rho\,\|\,\sigma(F))]$. It is maximal exactly when $\sigma(F)=\rho$ almost surely, that is, when $F(u,v_a)-F(u,v_b)=\log r(v_a\mid u)-\log r(v_b\mid u)$ for almost all pairs.
\end{proof}

The proposition reads a training table as the outcome of an evolution that has already been run: each real row is the survivor of its kin group, and telling the survivor from its kin is the same problem as choosing the survivor of a new group. This is the contrastive argument of ranking losses \citep{ma2018nce,oord2018cpc}, here with the conditional proposal of the evolution strategy as noise. Two things follow. The fitness is learned from the training rows and their kin alone, and by the first claim of \cref{prop:sib} it then serves every population. And since no gene waits for the lineages that the genes before it produce, the fits of different genes are independent.

\section{BREED: Boosted Ratio Estimates Turn Evolution into a Data Generator}
\label{sec:method}

BREED turns these results into a generator. Its key idea is that the training table is itself a surviving population: every training row has already won, for each of its genes, a tournament against its kin, so the fitness is learned once from the table and then replayed on new lineages. Trees are used twice: a forest finds the mates that supply candidate values, and a boosted critic decides which candidate survives. The population holds $\mu$ lineages. The genes follow the column order of the table, numerical genes are normal scores by mid-rank, and the first gene is drawn from its training marginal.

\subsection{Variation by Mates}
For gene $j=k+1$ a bagged forest of $T$ regression trees is fitted to predict the gene from the prefix on the training rows \citep{meinshausen2006qrf}. Let $\ell_t(u)$ be the leaf of tree $t$ that holds a prefix $u$. The mates of a prefix in tree $t$ are the training rows in its leaf, and a candidate is the gene of a random mate in a random tree,
\begin{equation}
\begin{aligned}
v &= x_{i',j},\qquad t\sim U\{1,\dots,T\},\\
i' &\sim U\{i':\ \ell_t(x_{i',1:k})=\ell_t(u)\}.
\end{aligned}
\label{eq:mate}
\end{equation}
Mates differ from gene to gene, so a row is assembled from the genes of many training rows. A categorical gene with at most 64 values needs no forest: all its values are candidates, with the log training frequency as prior weight $w_v=\log\hat p_j(v)$; otherwise $w_v=0$.

\textbf{Kin of a training row.} Training row $i$ has prefix $u_i=x_{i,1:k}$. Its kin are $G-1$ candidates of \cref{eq:mate} for the prefix $u_i$, drawn among the other rows,
\begin{equation}
K_i=\{x_{i_1,j},\dots,x_{i_{G-1},j}\},\qquad i_b\neq i,
\label{eq:kin}
\end{equation}
so a row never meets its own gene among its kin.

\subsection{Survivor Fitness}
The critic sees the prefix, a value of the new gene, and the residual of that value against a helper regression $m_j$ of the gene on the prefix,
\begin{equation}
\phi(u,v)=\big(u,\ v,\ v-m_j(u)\big).
\label{eq:feat}
\end{equation}
It is a gradient-boosted tree ensemble \citep{ke2017lightgbm} that maximizes the empirical survivor likelihood of \cref{eq:surv},
\begin{equation}
\hat{\mathcal L}_j(F)=\sum_{i}\log\frac{e^{F(\phi(u_i,x_{i,j}))}}{e^{F(\phi(u_i,x_{i,j}))}+\sum_{v\in K_i}e^{F(\phi(u_i,v))}}.
\label{eq:fit}
\end{equation}
Each boosting round uses the gradient $y-\sigma$ and the curvature $\sigma(1-\sigma)$ of every group member, where $\sigma$ is the softmax of $F$ within the group and $y$ marks the real gene. The training rows are split into two folds; $F^{(a)}$ is fitted on fold $a$ with $m_j$ fitted on the other fold, so that real genes and kin are both out of sample for the helper, and the fitness is the average $F=\frac12(F^{(1)}+F^{(2)})$. For an enumerated categorical gene the kin are values drawn from the training frequencies and the critic is the logit of a classifier between real genes and kin, the ratio of \cref{eq:ratio}. For the target column the proposal is sharper: a boosted classifier of the other fold gives $\hat\pi(v\mid u)$, kin are drawn from $\hat\pi$, and $w_v=\log\hat\pi(v\mid u)$ replaces the training frequency.

\subsection{Tournament and Projection}
A lineage with prefix $u$ draws $R$ candidates by \cref{eq:mate} and keeps one by the Gumbel-max rule \citep{kool2019gumbel},
\begin{equation}
\begin{aligned}
x_{k+1} &= \arg\max_{i\le R}\ \big\{F(\phi(u,v_i))+w_{v_i}+b_{v_i}+\zeta_i\big\},\\
\zeta_i &\sim\mathrm{Gumbel}(0,1),
\end{aligned}
\label{eq:tour}
\end{equation}
which draws a sibling with probability proportional to $e^{F+w+b}$, the selection of \cref{prop:sib}. The offsets $b$ are zero for numerical genes.

\textbf{Marginal projection.} Selection builds the dependence between genes but can tilt the distribution of a single column. For a categorical gene the offsets $b_v$ are set so that the share of every value among the survivors equals its training share,
\begin{equation}
\frac{1}{\mu}\sum_{l=1}^{\mu}\frac{e^{F_{l,v}+w_v+b_v}}{\sum_{v'}e^{F_{l,v'}+w_{v'}+b_{v'}}}=\hat p_j(v)\quad\text{for all } v,
\label{eq:catproj}
\end{equation}
which a few updates of $b$ solve. At the end each numerical column is mapped to its training marginal by rank,
\begin{equation}
z_{(l),j} \leftarrow \hat Q_j\big((l-\tfrac12)/\mu\big), \qquad l=1,\dots,\mu,
\label{eq:rank}
\end{equation}
where $z_{(l),j}$ is the $l$-th smallest value of column $j$ and $\hat Q_j$ is the quantile function of the training column. The map is monotone per column, so it keeps the dependence the tournaments built and makes numerical marginals exact.

\subsection{Fit Once, Sample Many}
\Cref{eq:kin,eq:fit} touch training rows only. The $D-1$ genes are therefore $D-1$ independent fits that run in parallel, each with one forest, two helpers and two critics on at most $D$ features. Nothing is trained across noise levels, and one fit serves any number of samplings: a sampling pass looks up the leaves of every lineage, scores its $R$ candidates and draws the winners.

\begin{algorithm}[t]
\caption{BREED}
\label{alg:breed}
\begin{algorithmic}[1]
\STATE {\bfseries Input:} table $\D$ with $D$ columns, sizes $\mu$, $R$
\FOR{$k=1$ {\bfseries to} $D-1$ {\bfseries in parallel}}
\STATE forest and kin $K_i$ $\leftarrow$ \cref{eq:mate,eq:kin}
\STATE fitness $F_{k+1}\leftarrow\arg\max_F\hat{\mathcal L}_{k+1}(F)$, \cref{eq:fit}
\ENDFOR
\STATE gene 1 of every lineage $\sim$ training marginal
\FOR{$k=1$ {\bfseries to} $D-1$}
\STATE candidates $v_1,\dots,v_R$ $\leftarrow$ \cref{eq:mate}
\STATE offsets $b$ $\leftarrow$ \cref{eq:catproj} \ (categorical genes)
\STATE gene $k+1$ $\leftarrow$ tournament with $F_{k+1}$, \cref{eq:tour}
\ENDFOR
\STATE numerical genes $\leftarrow$ rank projection, \cref{eq:rank}
\STATE {\bfseries Output:} the $\mu$ lineages in the original columns
\end{algorithmic}
\end{algorithm}

\begin{table*}[t]
\caption{Results on the seven benchmark tables (metrics in \cref{sec:exp}). Upper block: Shape and Trend error in \%. Lower block: C2ST and MLE. Baselines are our runs of the authors' code under one budget; published values are in \cref{app:pub}. Mean $\pm$ std over 20 samplings (MLE of BREED on Diabetes: 6); C2ST as a mean.}
\label{tab:main}
\centering\scriptsize
\setlength{\tabcolsep}{2.2pt}\renewcommand{\arraystretch}{1.15}
\resizebox{\textwidth}{!}{\begin{tabular}{l|cc|cc|cc|cc|cc|cc|cc}
\hline
 & \multicolumn{2}{c|}{Adult} & \multicolumn{2}{c|}{Default} & \multicolumn{2}{c|}{Shoppers} & \multicolumn{2}{c|}{Magic} & \multicolumn{2}{c|}{Beijing} & \multicolumn{2}{c|}{News} & \multicolumn{2}{c}{Diabetes} \\
\hline
Method & Shape $\downarrow$ & Trend $\downarrow$ & Shape $\downarrow$ & Trend $\downarrow$ & Shape $\downarrow$ & Trend $\downarrow$ & Shape $\downarrow$ & Trend $\downarrow$ & Shape $\downarrow$ & Trend $\downarrow$ & Shape $\downarrow$ & Trend $\downarrow$ & Shape $\downarrow$ & Trend $\downarrow$ \\
\hline
TabDDPM & 1.51{\scriptsize$\pm$0.05} & 3.02{\scriptsize$\pm$0.34} & 1.73{\scriptsize$\pm$0.10} & 8.43{\scriptsize$\pm$2.11} & 1.25{\scriptsize$\pm$0.08} & 2.38{\scriptsize$\pm$0.36} & 1.10{\scriptsize$\pm$0.10} & 2.12{\scriptsize$\pm$0.42} & 0.71{\scriptsize$\pm$0.05} & 2.14{\scriptsize$\pm$0.25} & 3.70{\scriptsize$\pm$0.04} & 2.17{\scriptsize$\pm$0.25} & 3.40{\scriptsize$\pm$0.02} & 6.63{\scriptsize$\pm$0.24} \\
TabSyn & 0.84{\scriptsize$\pm$0.08} & 1.94{\scriptsize$\pm$0.31} & 1.04{\scriptsize$\pm$0.08} & 2.49{\scriptsize$\pm$0.65} & 1.67{\scriptsize$\pm$0.07} & 2.48{\scriptsize$\pm$0.11} & 0.86{\scriptsize$\pm$0.10} & 0.84{\scriptsize$\pm$0.20} & 2.80{\scriptsize$\pm$0.10} & 4.24{\scriptsize$\pm$0.08} & 4.82{\scriptsize$\pm$0.04} & 2.25{\scriptsize$\pm$0.03} & 1.94{\scriptsize$\pm$0.02} & 4.20{\scriptsize$\pm$0.04} \\
TabDiff & 0.70{\scriptsize$\pm$0.04} & 1.60{\scriptsize$\pm$0.17} & 1.22{\scriptsize$\pm$0.10} & 3.86{\scriptsize$\pm$0.76} & 1.33{\scriptsize$\pm$0.09} & 1.87{\scriptsize$\pm$0.10} & 0.82{\scriptsize$\pm$0.08} & 0.89{\scriptsize$\pm$0.19} & 1.01{\scriptsize$\pm$0.06} & 2.64{\scriptsize$\pm$0.13} & 2.97{\scriptsize$\pm$0.04} & 1.59{\scriptsize$\pm$0.02} & 1.18{\scriptsize$\pm$0.02} & 2.78{\scriptsize$\pm$0.15} \\
TabDLM & 0.84{\scriptsize$\pm$0.05} & 1.85{\scriptsize$\pm$0.15} & 1.49{\scriptsize$\pm$0.12} & 4.00{\scriptsize$\pm$1.00} & 1.33{\scriptsize$\pm$0.10} & 1.88{\scriptsize$\pm$0.10} & 2.19{\scriptsize$\pm$0.15} & 1.98{\scriptsize$\pm$0.36} & 1.06{\scriptsize$\pm$0.05} & 2.33{\scriptsize$\pm$0.15} & 1.87{\scriptsize$\pm$0.05} & 1.48{\scriptsize$\pm$0.03} & 0.77{\scriptsize$\pm$0.02} & 1.93{\scriptsize$\pm$0.09} \\
TabPC & 0.66{\scriptsize$\pm$0.05} & 1.79{\scriptsize$\pm$0.07} & 0.50{\scriptsize$\pm$0.05} & 4.86{\scriptsize$\pm$1.69} & 0.76{\scriptsize$\pm$0.05} & 1.68{\scriptsize$\pm$0.15} & 0.86{\scriptsize$\pm$0.07} & 1.45{\scriptsize$\pm$0.50} & 0.55{\scriptsize$\pm$0.04} & 2.36{\scriptsize$\pm$0.22} & 0.62{\scriptsize$\pm$0.03} & 2.02{\scriptsize$\pm$0.23} & 0.47{\scriptsize$\pm$0.02} & 1.64{\scriptsize$\pm$0.10} \\
TabKDE & 1.53{\scriptsize$\pm$0.05} & 3.84{\scriptsize$\pm$0.19} & 1.55{\scriptsize$\pm$0.03} & 10.72{\scriptsize$\pm$2.07} & 2.44{\scriptsize$\pm$0.10} & 4.40{\scriptsize$\pm$0.15} & 0.79{\scriptsize$\pm$0.06} & 2.92{\scriptsize$\pm$0.69} & 1.10{\scriptsize$\pm$0.05} & 3.70{\scriptsize$\pm$0.17} & 2.40{\scriptsize$\pm$0.04} & 2.80{\scriptsize$\pm$0.17} & 2.35{\scriptsize$\pm$0.02} & 4.62{\scriptsize$\pm$0.19} \\
\hline
BREED (ours) & \textbf{0.22{\scriptsize$\pm$0.02}} & \textbf{1.08{\scriptsize$\pm$0.03}} & \textbf{0.12{\scriptsize$\pm$0.02}} & \textbf{0.81{\scriptsize$\pm$0.05}} & \textbf{0.28{\scriptsize$\pm$0.03}} & \textbf{1.23{\scriptsize$\pm$0.04}} & \textbf{0.02{\scriptsize$\pm$0.01}} & \textbf{0.41{\scriptsize$\pm$0.06}} & \textbf{0.26{\scriptsize$\pm$0.03}} & \textbf{1.57{\scriptsize$\pm$0.04}} & \textbf{0.02{\scriptsize$\pm$0.00}} & \textbf{0.71{\scriptsize$\pm$0.03}} & \textbf{0.35{\scriptsize$\pm$0.01}} & \textbf{1.53{\scriptsize$\pm$0.01}} \\
\hline
\multicolumn{15}{c}{}\\[-5pt]
\hline
Method & C2ST $\uparrow$ & MLE $\uparrow$ & C2ST $\uparrow$ & MLE $\uparrow$ & C2ST $\uparrow$ & MLE $\uparrow$ & C2ST $\uparrow$ & MLE $\uparrow$ & C2ST $\uparrow$ & MLE $\downarrow$ & C2ST $\uparrow$ & MLE $\downarrow$ & C2ST $\uparrow$ & MLE $\uparrow$ \\
\hline
TabDDPM & 0.9462 & 0.902{\scriptsize$\pm$0.003} & 0.9110 & 0.747{\scriptsize$\pm$0.005} & 0.9515 & 0.915{\scriptsize$\pm$0.004} & 0.9758 & \textbf{0.941{\scriptsize$\pm$0.002}} & 0.9883 & \textbf{0.459{\scriptsize$\pm$0.009}} & 0.9384 & 0.815{\scriptsize$\pm$0.003} & 0.5723 & \textbf{0.691{\scriptsize$\pm$0.004}} \\
TabSyn & 0.9879 & 0.911{\scriptsize$\pm$0.001} & 0.9895 & 0.760{\scriptsize$\pm$0.004} & 0.9411 & 0.916{\scriptsize$\pm$0.004} & 0.9966 & 0.937{\scriptsize$\pm$0.002} & 0.9301 & 0.626{\scriptsize$\pm$0.002} & 0.9029 & 0.825{\scriptsize$\pm$0.002} & 0.5707 & 0.682{\scriptsize$\pm$0.002} \\
TabDiff & 0.9962 & 0.912{\scriptsize$\pm$0.001} & 0.9700 & 0.761{\scriptsize$\pm$0.005} & 0.9825 & \textbf{0.920{\scriptsize$\pm$0.003}} & 0.9988 & 0.936{\scriptsize$\pm$0.003} & 0.9752 & 0.554{\scriptsize$\pm$0.008} & 0.9779 & 0.819{\scriptsize$\pm$0.002} & 0.9482 & \textbf{0.691{\scriptsize$\pm$0.003}} \\
TabDLM & 0.9843 & 0.910{\scriptsize$\pm$0.001} & 0.9665 & 0.761{\scriptsize$\pm$0.003} & 0.9720 & \textbf{0.920{\scriptsize$\pm$0.003}} & 0.9372 & 0.925{\scriptsize$\pm$0.003} & 0.9610 & 0.622{\scriptsize$\pm$0.004} & 0.9686 & 0.817{\scriptsize$\pm$0.002} & 0.9798 & 0.688{\scriptsize$\pm$0.002} \\
TabPC & 0.9925 & 0.916{\scriptsize$\pm$0.001} & 0.9987 & 0.747{\scriptsize$\pm$0.004} & 0.9991 & 0.897{\scriptsize$\pm$0.003} & 0.9975 & 0.935{\scriptsize$\pm$0.003} & 0.9994 & 0.655{\scriptsize$\pm$0.003} & 0.9981 & 0.831{\scriptsize$\pm$0.002} & \textbf{1.0000} & 0.688{\scriptsize$\pm$0.002} \\
TabKDE & 0.9505 & 0.905{\scriptsize$\pm$0.004} & 0.9552 & 0.744{\scriptsize$\pm$0.014} & 0.8947 & 0.915{\scriptsize$\pm$0.008} & 0.9979 & 0.934{\scriptsize$\pm$0.002} & 0.9517 & 0.651{\scriptsize$\pm$0.003} & 0.9394 & 0.822{\scriptsize$\pm$0.003} & 0.7294 & 0.661{\scriptsize$\pm$0.002} \\
\hline
BREED (ours) & \textbf{1.0000} & \textbf{0.917{\scriptsize$\pm$0.002}} & \textbf{1.0000} & \textbf{0.766{\scriptsize$\pm$0.004}} & \textbf{1.0000} & 0.917{\scriptsize$\pm$0.003} & \textbf{1.0000} & 0.935{\scriptsize$\pm$0.002} & \textbf{1.0000} & 0.516{\scriptsize$\pm$0.005} & \textbf{1.0000} & \textbf{0.814{\scriptsize$\pm$0.002}} & \textbf{1.0000} & 0.683{\scriptsize$\pm$0.002} \\
\hline
\end{tabular}
}
\end{table*}

\section{Experiments}
\label{sec:exp}

\subsection{Setup}
\textbf{Protocol.} We follow the benchmark of TabDiff \citep{shi2025tabdiff}: the seven tables Adult, Default, Shoppers, Magic, Beijing, News and Diabetes with the official preprocessing and train/test splits, and the official evaluation code with one fix (\cref{app:base}). \emph{Shape} and \emph{Trend} are the errors of single-column distributions and of pairwise column dependence. \emph{C2ST} is the detection score of a logistic classifier between real and generated rows, where 1 means they cannot be told apart. \emph{MLE} trains XGBoost \citep{chen2016xgboost} on generated rows and tests on real test rows (AUC, or RMSE for the regression tables Beijing and News).

\textbf{Baselines.} We compare with six generators: the diffusion models of the benchmark, TabDDPM \citep{kotelnikov2023tabddpm}, TabSyn \citep{zhang2024tabsyn} and TabDiff, and three generators of 2026, TabDLM \citep{cai2026tabdlm}, TabPC \citep{scassola2026sobering} and TabKDE \citep{alishahi2026tabkde}. We rerun each with its authors' code on the same splits and evaluation. Network sizes are matched at about 11M parameters, the size of the three benchmark models, which reduces TabDLM and TabPC from the sizes of their papers. \Cref{app:base} details each reproduction.

\textbf{Settings.} BREED uses one setting on every table, with $R=16$ siblings, kin groups of three and a population as large as the training table (\cref{app:breedset}). It is fitted once per table and sampled 20 times, as every baseline is. BREED runs without a GPU on 4 cores of an Intel Xeon cloud CPU at 2.3 GHz, and we also time it on an Apple M4 machine with 10 cores. Each baseline run uses one NVIDIA RTX 5060 Ti with bf16 arithmetic and compiled kernels where the method allows them.

\subsection{Benchmark Results}

\begin{table}[t]
\caption{Five UCI tables with properties the benchmark lacks, all methods with the settings of \cref{tab:main}. Upper block: Trend error (\%, $\downarrow$). Lower block: MLE (RMSE $\downarrow$ on Abalone and Wine; AUC $\uparrow$ on Bank; accuracy $\uparrow$ on Dry Bean and Gesture). Mean $\pm$ std over 5 samplings per method and table.}
\label{tab:more}
\centering\scriptsize\setlength{\tabcolsep}{3.5pt}
\resizebox{\columnwidth}{!}{\begin{tabular}{l|c|c|c|c|c}
\hline
 & Abalone & Wine & Bank & Dry Bean & Gesture\\
\hline
Rows / columns & 4.2k / 9 & 6.5k / 13 & 45k / 17 & 13.6k / 17 & 9.9k / 33\\
\hline
\multicolumn{6}{l}{Trend error $\downarrow$}\\
\hline
SMOTE & 4.14{\scriptsize$\pm$1.75} & 3.20{\scriptsize$\pm$0.85} & 3.81{\scriptsize$\pm$2.81} & 1.05{\scriptsize$\pm$0.17} & 3.24{\scriptsize$\pm$0.46} \\
TabDDPM & 2.37{\scriptsize$\pm$1.05} & 2.49{\scriptsize$\pm$0.48} & 3.65{\scriptsize$\pm$0.38} & 0.85{\scriptsize$\pm$0.25} & 4.13{\scriptsize$\pm$0.44} \\
TabSyn & 2.30{\scriptsize$\pm$0.39} & 1.52{\scriptsize$\pm$0.19} & 1.36{\scriptsize$\pm$0.11} & 1.71{\scriptsize$\pm$0.20} & 2.18{\scriptsize$\pm$0.18} \\
TabDiff & 2.56{\scriptsize$\pm$0.19} & 10.10{\scriptsize$\pm$0.29} & 1.81{\scriptsize$\pm$0.08} & 0.67{\scriptsize$\pm$0.07} & 2.57{\scriptsize$\pm$0.04} \\
TabDLM & 2.69{\scriptsize$\pm$0.30} & 2.17{\scriptsize$\pm$0.09} & 1.71{\scriptsize$\pm$0.09} & 2.00{\scriptsize$\pm$0.12} & 5.02{\scriptsize$\pm$0.15} \\
TabPC & 3.25{\scriptsize$\pm$0.86} & 2.27{\scriptsize$\pm$0.35} & 1.08{\scriptsize$\pm$0.17} & 1.87{\scriptsize$\pm$0.21} & 3.15{\scriptsize$\pm$0.12} \\
TabKDE & 4.23{\scriptsize$\pm$1.54} & 3.36{\scriptsize$\pm$0.74} & 4.27{\scriptsize$\pm$0.20} & 2.37{\scriptsize$\pm$0.07} & 4.02{\scriptsize$\pm$0.28} \\
BREED (ours) & \textbf{0.83{\scriptsize$\pm$0.16}} & \textbf{0.71{\scriptsize$\pm$0.08}} & \textbf{0.65{\scriptsize$\pm$0.00}} & \textbf{0.45{\scriptsize$\pm$0.03}} & \textbf{1.09{\scriptsize$\pm$0.06}} \\
\hline
\multicolumn{6}{l}{MLE}\\
\hline
Real rows & 0.193 & 0.125 & 0.932 & 0.918 & 0.683\\
SMOTE & 0.212{\scriptsize$\pm$0.002} & \textbf{0.130{\scriptsize$\pm$0.002}} & 0.922{\scriptsize$\pm$0.002} & 0.914{\scriptsize$\pm$0.006} & \textbf{0.641{\scriptsize$\pm$0.016}} \\
TabDDPM & 0.204{\scriptsize$\pm$0.006} & \textbf{0.130{\scriptsize$\pm$0.003}} & 0.919{\scriptsize$\pm$0.002} & \textbf{0.918{\scriptsize$\pm$0.003}} & 0.612{\scriptsize$\pm$0.009} \\
TabSyn & 0.197{\scriptsize$\pm$0.005} & 0.133{\scriptsize$\pm$0.001} & 0.914{\scriptsize$\pm$0.003} & 0.906{\scriptsize$\pm$0.004} & 0.533{\scriptsize$\pm$0.014} \\
TabDiff & 0.195{\scriptsize$\pm$0.002} & 0.159{\scriptsize$\pm$0.000} & 0.922{\scriptsize$\pm$0.003} & 0.914{\scriptsize$\pm$0.005} & 0.510{\scriptsize$\pm$0.012} \\
TabDLM & 0.205{\scriptsize$\pm$0.002} & 0.138{\scriptsize$\pm$0.001} & 0.916{\scriptsize$\pm$0.001} & 0.913{\scriptsize$\pm$0.004} & 0.273{\scriptsize$\pm$0.009} \\
TabPC & 0.211{\scriptsize$\pm$0.005} & 0.141{\scriptsize$\pm$0.001} & \textbf{0.924{\scriptsize$\pm$0.004}} & 0.896{\scriptsize$\pm$0.003} & 0.462{\scriptsize$\pm$0.005} \\
TabKDE & 0.202{\scriptsize$\pm$0.004} & 0.134{\scriptsize$\pm$0.002} & 0.902{\scriptsize$\pm$0.003} & 0.885{\scriptsize$\pm$0.005} & 0.506{\scriptsize$\pm$0.007} \\
BREED (ours) & \textbf{0.194{\scriptsize$\pm$0.002}} & 0.132{\scriptsize$\pm$0.001} & 0.921{\scriptsize$\pm$0.001} & 0.910{\scriptsize$\pm$0.003} & 0.534{\scriptsize$\pm$0.009} \\
\hline
\end{tabular}}
\end{table}

\textbf{Fidelity.} BREED has the lowest shape and trend errors on all seven tables (\cref{tab:main}), and its lead is widest on the widest table: on News, with 48 columns, its trend error is half that of the best baseline. The two errors have different sources. Shape is exact by construction, because the rank projection returns every numerical marginal of the training table. Trend comes from the tournaments, which build the dependence between columns one gene at a time, each judged against all the genes already revealed.

\textbf{Detection and utility.} The detector of the benchmark cannot tell BREED rows from real ones on any table. Models trained on them are the best of all generators on Adult and Default and close to the best elsewhere. On News they train the best regressor, just ahead of TabDDPM. On Beijing only TabDDPM is ahead, and it gets there by copying: 95\% of its rows sit closer to a training row than to an unseen one (\cref{app:dcr}), so its utility comes from memorized rows rather than from new ones.

\begin{figure*}[t]
\centering
\includegraphics[width=\textwidth]{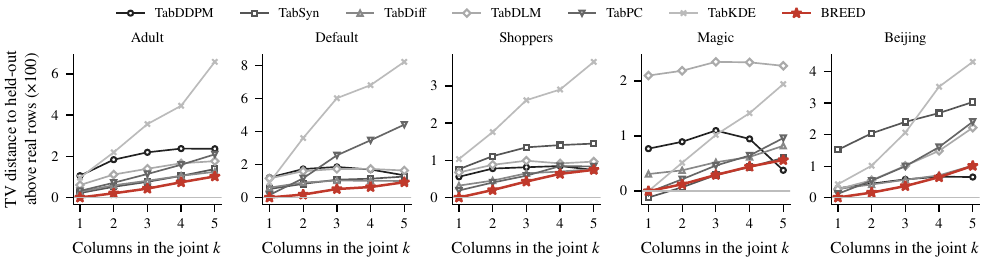}
\caption{Excess total variation distance to the held-out rows on random joints of $k$ columns, above that of the real training rows; one sampling per method.}
\label{fig:korder}
\end{figure*}

\subsection{Tables of Other Shapes}
Do the gains hold outside the benchmark, whose seven tables are much alike? \Cref{tab:more} adds five UCI tables, each with something the benchmark lacks: few rows (Abalone), an ordinal target over two wine types (Wine), a rare positive class among mostly categorical columns (Bank), seven classes over nearly collinear measurements (Dry Bean) and 32 motion features (Gesture). Every method keeps its settings. BREED has the lowest trend error on all five, about half that of the best baseline on three of them. Nothing in the method is tuned to a kind of table: a critic that sees every revealed gene works the same way on few rows, rare classes or collinear columns.

\subsection{The Width Wall}
\begin{figure}[h]
\centering
\includegraphics[width=\columnwidth]{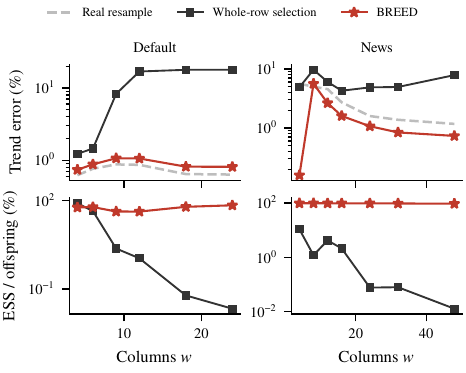}
\caption{Whole-row selection against BREED on the first $w$ columns of Default and News. Top: trend error; the dashed line is a resample of the real table. Bottom: effective sample size as a share of the offspring, mean over genes for BREED.}
\label{fig:width}
\end{figure}

\Cref{prop:jump} predicts that selection on whole rows breaks down as a table widens, and it does (\cref{fig:width}). We draw every column of an offspring from its training marginal, fit a tree critic on whole rows and resample the offspring in proportion to its ratio. At 24 columns of Default only two offspring in ten thousand carry weight, and the trend error explodes. BREED keeps a large share of every kin group alive at every width, because each of its tournaments compares values of a single column.

\subsection{Dependence Beyond Pairs}
\label{sec:korder}

Trend looks at pairs of columns only, so we also compare joints of up to five columns (\cref{fig:korder}): for each $k$, the total variation distance between 200 random $k$-column joints of a generated table and of the held-out rows, minus the same distance for the training rows. BREED gives the lowest curve almost everywhere. The exceptions are the five-column joints of Magic and Beijing, where TabDDPM is lower; on Beijing it is also the generator that copies most. As $k$ grows the baselines drift away from the held-out rows while BREED stays close to the training rows, since its critic judges a value against its whole context rather than against one partner at a time.

\subsection{Finer Views of Fidelity}
\label{sec:fine}

A generator can pass shape and trend and still put numbers in the wrong subgroup, thin out rare categories or cut the tails. \Cref{tab:fine} checks each of these against the held-out rows: the distribution of a numerical column within the two largest groups of a categorical one (Cond.), the frequency of categories rarer than 1\% (Rare), the extreme quantiles (Tails), the density on the first two principal components (PCA), exact copies of training rows, and how well a boosted-tree detector tells generated from real rows (Detect). BREED is the closest on every view and the hardest to detect, and on subgroups nearly as close as the training rows themselves. Mates bring along the subgroup a value came from, and the rank projection returns the training tails exactly. It copies no more often than a held-out table repeats the training one.

\begin{table}[t]
\caption{Finer views of fidelity against the held-out rows, mean over the seven tables, one sampling per method; the definitions of all measures are in \cref{app:ana}.}
\label{tab:fine}
\centering\footnotesize\setlength{\tabcolsep}{3.2pt}
\resizebox{\columnwidth}{!}{\begin{tabular}{l|c|c|c|c|c|c}
\hline
Method & Cond.\ $\downarrow$ & Rare $\downarrow$ & Tails $\downarrow$ & PCA $\downarrow$ & Copies (\%) & Detect $\downarrow$ \\
\hline
Real rows & 3.61 & -- & 0.109 & 13.4 & 0.42 & 50.2 \\
\hline
TabDDPM & 5.56 & 0.66 & 0.291 & 14.0 & 0.84 & 59.9 \\
TabSyn & 5.21 & 0.81 & 0.198 & 14.5 & 0.19 & 63.5 \\
TabDiff & 4.71 & 0.30 & 0.176 & 13.9 & 0.28 & 61.7 \\
TabDLM & 4.82 & 0.32 & 0.218 & 14.3 & 0.21 & 57.5 \\
TabPC & 4.57 & 0.26 & 0.128 & 15.1 & 0.21 & 62.2 \\
TabKDE & 5.83 & 0.34 & 0.210 & 16.0 & 0.05 & 76.6 \\
BREED (ours) & \textbf{3.94} & \textbf{0.25} & \textbf{0.109} & \textbf{13.7} & 0.23 & \textbf{57.3} \\
\hline
\end{tabular}
}
\end{table}

\begin{table}[t]
\caption{What each part of BREED contributes, on Default (means over samplings). Each row changes one part of the full method.}
\label{tab:abl}
\centering\footnotesize
\setlength{\tabcolsep}{3.5pt}
\resizebox{\columnwidth}{!}{\begin{tabular}{l|c|c|c|c|c}
\hline
 & Shape & Trend & $\alpha$ & $\beta$ & MLE \\
\hline
BREED & \textbf{0.12} & \textbf{0.81} & 99.57 & 49.96 & 0.766 \\
\quad no critic (random sibling) & 0.14 & 6.67 & 70.06 & 12.00 & 0.763 \\
\quad no rank projection & 0.58 & 7.90 & 99.64 & \textbf{50.55} & 0.767 \\
\quad no target classifier & 0.13 & \textbf{0.81} & \textbf{99.65} & 49.97 & 0.762 \\
\quad binary loss in place of \cref{eq:fit} & 0.13 & \textbf{0.81} & 99.62 & 49.92 & \textbf{0.769} \\
\hline
\end{tabular}
}
\end{table}

\subsection{What Selection Adds}

\begin{figure}[!htb]
\centering
\includegraphics[width=\columnwidth]{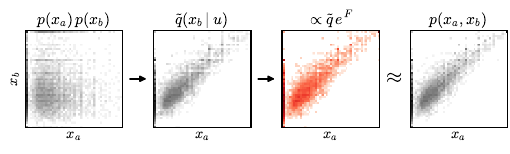}
\caption{One step of BREED on Shoppers, seen through two genes (bounce rate $x_a$, exit rate $x_b$): independent marginals, the kin proposal, the survivors of the tournaments, and the real rows. Log density.}
\label{fig:steps}
\end{figure}

\Cref{fig:steps} follows one step on Shoppers. Before $x_b$ is grown, the two genes are as good as independent; the mates of a lineage already pull $x_b$ toward its partner $x_a$, and the tournament settles the survivors on the real joint. Every part matters (\cref{tab:abl}). Without the critic a random sibling survives and the trend error on Default grows eightfold, so mates alone do not make a generator; Adult and Beijing break the same way. The rank projection carries the shape error and the target classifier the downstream utility. A critic fitted by the binary loss of \cref{eq:ratio} reaches the same scores as the survivor loss, as \cref{prop:surv} predicts.

\begin{figure}[!htb]
\centering
\includegraphics[width=\columnwidth]{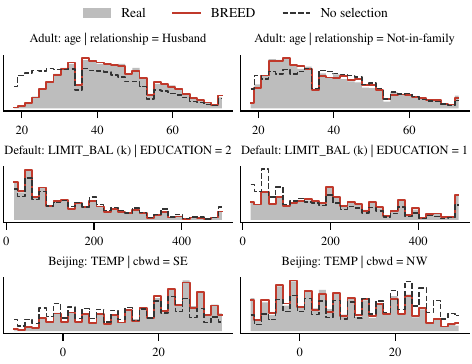}
\caption{A numerical column within the two largest groups of a categorical one: real rows, BREED, and BREED without selection.}
\label{fig:cond}
\end{figure}

\begin{figure}[!htb]
\centering
\includegraphics[width=\columnwidth]{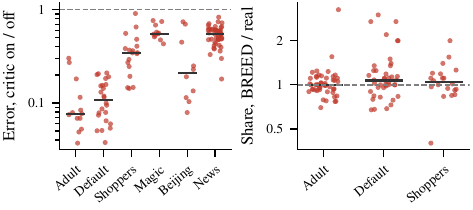}
\caption{Left: per gene, the error of the column's associations with all others with the critic on, over the error with it off (bars: medians; below 1, the critic helps). Right: share of each category rarer than 1\%, BREED over real.}
\label{fig:genes}
\end{figure}

The gain is not an average over a few lucky columns. With the critic switched off, the error of a column's associations with all the others rises on 124 of 128 genes (\cref{fig:genes}, left). It rises most where a column depends on categorical ones, as on Adult and Default, and least on Magic and News, whose numerical columns are already well explained by their mates. Selection also places numbers in the right subgroup (\cref{fig:cond}): within the two largest groups of a categorical column, a numerical column drawn by BREED sits within a total variation of 0.013 to 0.034 of the real one, and without the critic the same mates give 0.09 to 0.19.

\subsection{Mosaics, Not Copies}
\label{sec:mosaic}

A BREED row is a mosaic of many real rows, not a perturbed copy of one (\cref{tab:lineage}). Almost every numerical gene of a row comes from a different training row (Distinct), hardly any row takes more than half of its genes from one donor (Over half), and the donations spread over nearly the whole training table (Used) rather than piling up on a few favourite rows (Gini). A generated row is therefore as far from its nearest training row as a held-out row is (\cref{fig:dist}), and rare categories keep their frequencies, down to those seen only a few times in a hundred thousand training rows (\cref{fig:genes}, right).

\begin{table}[!htb]
\caption{Donors of the numerical genes of BREED rows, one full-size sampling per table. Shares in \%.}
\label{tab:lineage}
\centering\small
\setlength{\tabcolsep}{3pt}\resizebox{\columnwidth}{!}{\begin{tabular}{l|c|c|c|c|c|c}
\hline
Table & Genes & Distinct (\%) & Largest (\%) & Over half (\%) & Used (\%) & Gini \\
\hline
Adult & 5 & 99.4 & 20.6 & 0.04 & 99.2 & 0.25 \\
Default & 13 & 96.6 & 10.6 & 0.00 & 100.0 & 0.16 \\
Shoppers & 9 & 95.4 & 15.3 & 0.06 & 100.0 & 0.20 \\
Magic & 9 & 94.0 & 16.4 & 0.10 & 100.0 & 0.20 \\
Beijing & 7 & 96.6 & 17.6 & 0.07 & 99.9 & 0.22 \\
News & 45 & 97.7 & 3.8 & 0.00 & 100.0 & 0.09 \\
\hline
\end{tabular}
}
\end{table}

\subsection{Quality per CPU Minute}
A fit takes 4 to 36 seconds on our Apple M4 machine and at most two minutes on the 4-core cloud CPU, a sampling about as long, and both grow linearly in rows and columns (\cref{tab:time,app:cost}). On the same four cores an official run of a baseline takes from a quarter of an hour to most of a day per table before its first row. Stopping the baselines early does not close the gap: none of them reaches the trend error of BREED after 1, 5 or 20\% of its training (\cref{fig:compute}). One fit serves every sampling, because the survivor likelihood never sees a generated row.

\section{Conclusion}
\label{sec:next}

We started from a simple question: if a reverse diffusion step is selection, can selection alone generate data? The answer we found is yes, provided that the fitness is a density ratio, that the noise ladder reveals one column at a time, and that every training row is treated as the survivor of its kin. BREED puts these ideas into an evolution strategy with boosted trees. It trains no generator, and after a fit of 4 to 36 seconds on an Apple M4 CPU it gives lower shape and trend errors than six diffusion and other recent generators on seven standard benchmark tables. We would be glad to see this reading of diffusion carried to other kinds of data.

\FloatBarrier
\setlength{\bibsep}{0.3pt plus 0.3pt}
\bibliography{refs}
\bibliographystyle{icml2027}

\newpage
\appendix
\onecolumn
\section*{Appendix Contents}
\newcommand{\apptoc}[3]{\noindent\hspace{#1}\cref{#2}\quad #3\dotfill\pageref{#2}\par\vspace{2pt}}
\newcommand{\appsub}[2]{\noindent\hspace{1.5em}\ref{#1}\quad #2\dotfill\pageref{#1}\par\vspace{2pt}}
{\small
\apptoc{0em}{app:rw}{Extended Related Work}
\apptoc{0em}{app:repro}{Experimental Settings and Reproduction}
\appsub{app:base}{Baselines and Their Reproduction}
\appsub{app:breedset}{Settings of BREED}
\apptoc{0em}{app:add}{Additional Results}
\appsub{app:pub}{Published Results of the Baselines}
\appsub{app:dcr}{Distance to Training Rows}
\appsub{app:var}{Variants of BREED}
\appsub{app:ts}{A Variant for Time Series}
\appsub{app:abl}{Ablation on All Tables}
\appsub{app:sens}{Sensitivity to Settings}
\apptoc{0em}{app:ana}{Analyses of BREED}
\appsub{app:assoc}{Association Matrices}
\appsub{app:pca}{The Joint in Two Dimensions}
\appsub{app:lineage}{Genealogy of a Row}
\appsub{app:dist}{Distances to Real Rows}
\appsub{app:rare}{Rare Categories}
\appsub{app:cost}{Cost Scaling}
}
\vspace{6pt}\hrule

\section{Extended Related Work}
\label{app:rw}

\textbf{Motivations.} Two recent results made us take evolution strategies seriously again. EGGROLL \citep{sarkar2025eggroll} showed that low-rank perturbations let an evolution strategy train billion-parameter models about a hundred times faster than before, and \citet{qiu2025esllm} fine-tuned every parameter of large language models with an evolution strategy and found it a match for reinforcement learning. If selection can train models of that size, we wondered whether it could also take over the other half of a generative model, the sampling. The question also grew out of our years of work with evolutionary computation, most recently on bringing it together with large language models \citep{nguyen2026beginning}. It is not related to this paper, but it is where we learned to look for a selection step inside every search, and we are grateful for it.

The question is new, but the pieces around it are not, and the rest of this section walks through them. \Cref{tab:lit} first places BREED next to the generators it is compared with in \cref{sec:exp}. The deep generators differ in the model they train, a denoiser in data space or in a latent space, a language-model backbone or a circuit, but they share one requirement: every new table needs a new training run on a GPU before the first row can be drawn. SMOTE and TabKDE skip this training and place new rows around training rows. BREED fits only critics, on a CPU, and every row is the survivor of tournaments among kin.

\textbf{Generators for tabular data.} CTGAN brought adversarial training to mixed-type tables \citep{xu2019ctgan}. TabDDPM, TabSyn and TabDiff replaced it with diffusion in data space, in a latent space and with learned per-column schedules \citep{kotelnikov2023tabddpm,zhang2024tabsyn,shi2025tabdiff}. Forest-Diffusion keeps the noise ladder and fits one boosted regressor per noise level and column \citep{jolicoeur2024forest}. Recent work asks how far simple models go: SMOTE interpolates training rows \citep{chawla2002smote}, TabKDE samples around them with a copula kernel \citep{alishahi2026tabkde}, and probabilistic circuits match diffusion at lower cost \citep{scassola2026sobering}. Unmasking Trees and XGenBoost fit one boosted predictor per column and sample the columns in turn \citep{mccarter2024unmasking,achterberg2026xgenboost}. All of these train a generator, across noise levels or columns, or place new rows around training rows. BREED trains no generator: its trees only judge candidates, and a row survives when a critic cannot tell it from data.

\textbf{Evolution and diffusion.} \citet{zhang2025diffusion} derive an optimizer from the diffusion equations, and \citet{hartl2026hades} let a trained diffusion model propose offspring. \citet{wei2025evolvable} and \citet{yang2024diffusiones} steer a pretrained diffusion model with evolution strategy updates when the guidance signal has no gradient. In these methods the denoiser stays and the goal is optimization or guidance. Private Evolution moves a population toward private data by noisy nearest-neighbour votes \citep{lin2024pe,tran2026tabpe}, and \citet{liu2023gsd} evolve tables to match noisy statistical queries. Their fitness is designed for privacy accounting. Our fitness is the density ratio itself, which makes selection a sampler of the data distribution and lets it compete with diffusion.

\textbf{Critics as density ratios.} Classifier two-sample tests measure the gap between two samples by the accuracy of a classifier \citep{lopezpaz2017c2st}. Discriminator rejection sampling, boosted generative models and discriminator guidance use the classifier output to correct a generator that has already been trained \citep{azadi2019drs,grover2018boosted,kim2023dg}, and telescoping estimators chain such ratios along a noise ladder \citep{rhodes2020tre}. Adversarial random forests alternate a forest critic with resampling inside its leaves \citep{watson2023arf}. In every case a parametric model produces the candidates, or the critic is itself the density model. In BREED the candidates come from the variation operator of an evolution strategy and the critic only ranks siblings that differ in one column.

\textbf{Evolution strategies and population samplers.} Evolution strategies adapt a search distribution from ranked samples \citep{rechenberg1973,beyer2002es,hansen2001cma,wierstra2014nes} and scale well on CPUs \citep{salimans2017es}. They are used to optimize. Sequential Monte Carlo and birth-death samplers also select and move particles \citep{delmoral2006smc,lu2019birthdeath}, but they need the target density up to a constant. In data generation that density is unknown, and BREED learns the selection weights from samples at every generation.

\begin{table}[!htb]
\caption{The generators compared in this paper at a glance. Cost is the order of magnitude of one fit on a benchmark table.}
\label{tab:lit}
\centering\footnotesize\setlength{\tabcolsep}{5pt}\renewcommand{\arraystretch}{1.08}
\resizebox{\textwidth}{!}{\begin{tabular}{l|l|l|l}
\hline
Method & Main idea & Fitted for each new table & Cost \\
\hline
SMOTE \citep{chawla2002smote} & interpolation between neighbouring training rows & nothing & CPU, seconds \\
TabDDPM \citep{kotelnikov2023tabddpm} & Gaussian and multinomial diffusion in data space & denoiser & GPU, hours \\
TabSyn \citep{zhang2024tabsyn} & diffusion in the latent space of a variational autoencoder & autoencoder and denoiser & GPU, hours \\
TabDiff \citep{shi2025tabdiff} & joint continuous-time diffusion with learned per-column schedules & denoiser & GPU, hours \\
TabDLM \citep{cai2026tabdlm} & numerical diffusion joined with a masked language model & language-model backbone & GPU, hours \\
TabPC \citep{scassola2026sobering} & probabilistic circuit with exact likelihood & circuit & GPU, minutes \\
TabKDE \citep{alishahi2026tabkde} & copula kernel density around training rows & bandwidths & CPU, minutes \\
\hline
BREED (ours) & evolution strategy: tournaments among kin judged by a tree critic & critics only, no generator & CPU, seconds \\
\hline
\end{tabular}}
\end{table}

\section{Experimental Settings and Reproduction}
\label{app:repro}

\subsection{Baselines and Their Reproduction}
\label{app:base}
Every method is trained on the same split and scored by the official evaluation code over 20 samplings, with the validation target of the regression tables on the same log scale as the training and test targets. We reimplemented each baseline from its authors' code with their settings, models, epochs and model selection; its first training steps give the same losses as the released code. $\Delta$ in \cref{tab:repro} is the median over the seven tables of the relative difference of our errors from the published ones (\cref{tab:pub}); -- means nothing is published or nothing is trained.

\begin{table}[!htb]
\caption{Our reproduction of each baseline: what we changed, the speed-up of training per epoch (TabDDPM: per step) over the authors' code at their model sizes, on Adult and one RTX 5060 Ti GPU, and the change of errors from the published ones.}
\label{tab:repro}
\centering\footnotesize\setlength{\tabcolsep}{4pt}
\begin{tabular}{l|l|c|c|c}
\hline
Method & Our reproduction (changes to the authors' code) & Speed-up & $\Delta$Shape & $\Delta$Trend \\
\hline
TabDDPM & one-hot input, lr $3\cdot10^{-4}$, compiled bf16 steps & $\times$3.7 & $-$45\% & $-$21\% \\
TabSyn & same models, compiled bf16 steps on GPU-resident rows & $\times$4.4--6.1 & +5\% & +8\% \\
TabDiff & same model, compiled bf16 steps, fused EMA & $\times$11.5 & +5\% & +17\% \\
TabDLM & backbone 170M $\to$ 12M from scratch, one token per cell & $\times$59 & -- & -- \\
TabPC & 454M $\to$ 11M parameters, compiled steps & $\times$23 & $-$7\% & $-$4\% \\
TabKDE & exact distances by torch.cdist, vectorised sampler & $\times$0.8 & $-$1\% & $-$4\% \\
SMOTE & per class on multiclass tables (Table 2 only) & -- & -- & -- \\
\hline
\end{tabular}
\end{table}

\subsection{Settings of BREED}
\label{app:breedset}
BREED has no per-table tuning: \cref{tab:breedset} is the one setting used for every table in the paper. The genes follow the column order of the table, numerical genes are normal scores by mid-rank, and the first gene is drawn from its training marginal. The $D-1$ gene fits run in parallel on all cores, and one fit serves all 20 samplings. BREED runs on 4 cores of an Intel Xeon cloud CPU at 2.3 GHz and, for the timings in the text, on an Apple M4 machine with 10 cores; fit and sampling times on both machines are in \cref{tab:time}.

\begin{table}[!htb]
\caption{Settings of BREED, the same on every table.}
\label{tab:breedset}
\centering\small
\begin{tabular}{l|p{0.72\textwidth}}
\hline
Part & Setting \\
\hline
Population & $\mu$ = number of training rows, $R=16$ siblings per tournament \\
Mate forest & 30 bagged regression trees (63.2\% of rows each), up to 4095 leaves, at least 5 rows per leaf \\
Critic & LightGBM, 200 trees, 31 leaves, learning rate 0.1, at least 40 rows per leaf, row and column subsampling 0.8 and 0.9 \\
Kin groups & the real gene and two kin, survivor (softmax) loss, two folds averaged \\
Helper regression & LightGBM, 100 trees, 31 leaves, fitted on the other fold \\
Categorical genes & enumerated up to 64 values with log training frequency as prior; marginal projection by 50 updates \\
Target gene & helper classifier of 150 trees as proposal and prior \\
\hline
\end{tabular}
\end{table}

\section{Additional Results}
\label{app:add}

\subsection{Published Results of the Baselines}
\label{app:pub}

\Cref{tab:main} holds our own runs of every baseline under one budget. For reference, \cref{tab:pub} collects the numbers published under the same protocol, where $\alpha$-precision and $\beta$-recall measure sample-level fidelity and coverage \citep{alaa2022faithful}: all generators of the benchmark study of \citet{shi2025tabdiff}, and four later generators whose papers report nearly complete rows on these tables, TabbyFlow \citep{guzman2025efvfm}, CausalDiffTab \citep{zhang2025causaldifftab}, TabPC \citep{scassola2026sobering} and TabKDE \citep{alishahi2026tabkde}. The two lower blocks look at single rows: $\alpha$-precision and $\beta$-recall measure sample-level fidelity and coverage, and DCR is the share of generated rows closer to the training half than to a held-out half of the table, with 50 for unseen real rows. BREED has the highest $\alpha$-precision on five of the six tables evaluated, so its rows fall where real rows are typical. Its $\beta$-recall lies between 43 and 60, in the range of the other generators, and its DCR between 51.4 and 55.6, far from a generator that memorizes, such as TabDDPM on Beijing.

\begin{table}[!t]
\caption{Published results under the protocol of this paper (means). From top to bottom: Shape and Trend error (\%); C2ST and MLE; $\alpha$-precision and $\beta$-recall (\%); DCR (\%, 50 is ideal). The number after a method names the paper its row is taken from: [1] \citet{shi2025tabdiff}, [2] \citet{guzman2025efvfm}, [3] \citet{zhang2025causaldifftab}, [4] \citet{scassola2026sobering}, [5] \citet{alishahi2026tabkde}. BREED: means over 20 samplings (Diabetes: 5). OOM: out of memory in the source; --: not reported. Bold marks the best value.}
\label{tab:pub}
\centering\scriptsize
\setlength{\tabcolsep}{4pt}\renewcommand{\arraystretch}{1.1}
\resizebox{0.92\textwidth}{!}{\begin{tabular}{l|cc|cc|cc|cc|cc|cc|cc}
\hline
 & \multicolumn{2}{c|}{Adult} & \multicolumn{2}{c|}{Default} & \multicolumn{2}{c|}{Shoppers} & \multicolumn{2}{c|}{Magic} & \multicolumn{2}{c|}{Beijing} & \multicolumn{2}{c|}{News} & \multicolumn{2}{c}{Diabetes} \\
\hline
Method & Shape $\downarrow$ & Trend $\downarrow$ & Shape $\downarrow$ & Trend $\downarrow$ & Shape $\downarrow$ & Trend $\downarrow$ & Shape $\downarrow$ & Trend $\downarrow$ & Shape $\downarrow$ & Trend $\downarrow$ & Shape $\downarrow$ & Trend $\downarrow$ & Shape $\downarrow$ & Trend $\downarrow$ \\
\hline
CTGAN [1] & 16.84 & 20.23 & 16.83 & 26.95 & 21.15 & 13.08 & 9.81 & 7.00 & 21.39 & 22.95 & 16.09 & 5.37 & 9.82 & 18.95 \\
TVAE [1] & 14.22 & 14.15 & 10.17 & 19.50 & 24.51 & 18.67 & 8.25 & 5.82 & 19.16 & 18.01 & 16.62 & 6.17 & 18.86 & 32.74 \\
GOGGLE [1] & 16.97 & 45.29 & 17.02 & 21.94 & 22.33 & 23.90 & 1.90 & 9.47 & 16.93 & 45.94 & 25.32 & 23.19 & 24.92 & 27.56 \\
GReaT [1] & 12.12 & 17.59 & 19.94 & 70.02 & 14.51 & 45.16 & 16.16 & 10.23 & 8.25 & 59.60 & OOM & OOM & OOM & OOM \\
STaSy [1] & 11.29 & 14.51 & 5.77 & 5.96 & 9.37 & 8.49 & 6.29 & 6.61 & 6.71 & 8.00 & 6.89 & 3.07 & OOM & OOM \\
CoDi [1] & 21.38 & 22.49 & 15.77 & 68.41 & 31.84 & 17.78 & 11.56 & 6.53 & 16.94 & 7.07 & 32.27 & 11.10 & 21.13 & 29.21 \\
TabDDPM [1] & 1.75 & 3.01 & 1.57 & 4.89 & 2.72 & 6.61 & 1.01 & 1.70 & 1.30 & 2.71 & 78.75 & 13.16 & 31.44 & 51.54 \\
TabSyn [1] & 0.81 & 1.93 & 1.01 & 2.81 & 1.44 & 2.13 & 1.03 & 0.88 & 1.26 & 3.13 & 2.06 & 1.52 & 1.85 & 3.90 \\
TabDiff [1] & 0.63 & 1.49 & 1.24 & 2.55 & 1.28 & 1.74 & 0.78 & 0.76 & 1.03 & 2.59 & 2.35 & 1.28 & 0.89 & 2.20 \\
TabbyFlow [2] & 0.62 & 1.09 & 0.89 & 2.56 & 1.03 & 1.58 & 1.58 & 1.07 & 1.05 & 2.93 & 1.31 & 1.38 & -- & -- \\
CausalDiffTab [3] & 0.66 & 1.55 & 1.15 & 3.43 & 1.23 & 1.82 & 0.79 & 0.90 & 1.00 & 2.65 & 2.28 & 1.70 & 1.10 & 2.67 \\
TabPC [4] & 0.58 & 1.44 & 0.54 & 5.04 & 0.90 & 1.78 & 0.98 & 1.70 & 0.57 & 2.19 & 0.64 & 1.85 & 0.58 & 1.90 \\
TabKDE [5] & 1.54 & 4.05 & 1.53 & 11.33 & 2.46 & 4.39 & 0.80 & 2.80 & 1.40 & 3.80 & 2.53 & 2.95 & -- & -- \\
\hline
BREED (ours) & \textbf{0.22} & \textbf{1.08} & \textbf{0.12} & \textbf{0.81} & \textbf{0.28} & \textbf{1.23} & \textbf{0.02} & \textbf{0.41} & \textbf{0.26} & \textbf{1.57} & \textbf{0.02} & \textbf{0.71} & \textbf{0.34} & \textbf{1.52} \\
\hline
\multicolumn{15}{c}{}\\[-5pt]
\hline
Method & C2ST $\uparrow$ & MLE $\uparrow$ & C2ST $\uparrow$ & MLE $\uparrow$ & C2ST $\uparrow$ & MLE $\uparrow$ & C2ST $\uparrow$ & MLE $\uparrow$ & C2ST $\uparrow$ & MLE $\downarrow$ & C2ST $\uparrow$ & MLE $\downarrow$ & C2ST $\uparrow$ & MLE $\uparrow$ \\
\hline
CTGAN [1] & 0.5949 & 0.886 & 0.4875 & 0.696 & 0.7488 & 0.875 & 0.6728 & 0.855 & 0.7531 & 0.902 & 0.6947 & 0.880 & 0.5593 & 0.569 \\
TVAE [1] & 0.6315 & 0.878 & 0.6547 & 0.724 & 0.2962 & 0.871 & 0.7706 & 0.887 & 0.8659 & 0.770 & 0.4076 & 1.01 & 0.0487 & 0.594 \\
GOGGLE [1] & 0.1114 & 0.778 & 0.5163 & 0.584 & 0.1418 & 0.658 & 0.9526 & 0.654 & 0.4779 & 1.09 & 0.0745 & 0.877 & 0.0912 & 0.475 \\
GReaT [1] & 0.5376 & 0.913 & 0.4710 & 0.755 & 0.4285 & 0.902 & 0.4326 & 0.888 & 0.6893 & 0.653 & OOM & OOM & OOM & OOM \\
STaSy [1] & 0.4054 & 0.906 & 0.6814 & 0.752 & 0.5482 & 0.914 & 0.6939 & 0.934 & 0.7922 & 0.656 & 0.5287 & 0.871 & OOM & OOM \\
CoDi [1] & 0.2077 & 0.871 & 0.4595 & 0.525 & 0.2784 & 0.865 & 0.7206 & 0.932 & 0.7177 & 0.818 & 0.0201 & 1.21 & 0.0008 & 0.505 \\
TabDDPM [1] & 0.9755 & 0.907 & 0.9712 & 0.758 & 0.8349 & 0.918 & 0.9998 & 0.935 & 0.9513 & 0.592 & 0.0002 & 4.86 & 0.1980 & 0.521 \\
TabSyn [1] & 0.9910 & 0.909 & 0.9826 & 0.763 & 0.9662 & 0.914 & 0.9960 & \textbf{0.937} & 0.9528 & 0.580 & 0.9255 & 0.862 & 0.5953 & 0.684 \\
TabDiff [1] & 0.9950 & 0.912 & 0.9774 & 0.763 & 0.9843 & \textbf{0.921} & 0.9989 & 0.936 & 0.9781 & 0.555 & 0.9308 & 0.866 & 0.9865 & 0.689 \\
TabbyFlow [2] & 0.9953 & 0.902 & 0.9910 & 0.761 & 0.9810 & 0.910 & 0.9775 & 0.932 & 0.9466 & 0.746 & 0.9808 & 0.870 & -- & -- \\
CausalDiffTab [3] & 0.9963 & 0.914 & 0.9727 & 0.761 & 0.9812 & \textbf{0.921} & 0.9979 & \textbf{0.937} & 0.9776 & 0.561 & 0.9417 & 0.863 & 0.9564 & \textbf{0.692} \\
TabPC [4] & 0.9959 & 0.916 & 0.9999 & 0.744 & 0.9969 & 0.897 & 0.9953 & 0.932 & 0.9989 & 0.656 & 0.9960 & 0.886 & \textbf{1.0000} & 0.687 \\
TabKDE [5] & 0.9219 & 0.906 & 0.9579 & 0.745 & 0.9161 & 0.917 & \textbf{1.0000} & 0.934 & 0.9514 & 0.675 & 0.8819 & 0.869 & -- & -- \\
\hline
BREED (ours) & \textbf{1.0000} & \textbf{0.917} & \textbf{1.0000} & \textbf{0.766} & \textbf{1.0000} & 0.917 & \textbf{1.0000} & 0.935 & \textbf{1.0000} & \textbf{0.523} & \textbf{1.0000} & \textbf{0.854} & \textbf{1.0000} & 0.684 \\
\hline
\multicolumn{15}{c}{}\\[-5pt]
\hline
Method & $\alpha$ $\uparrow$ & $\beta$ $\uparrow$ & $\alpha$ $\uparrow$ & $\beta$ $\uparrow$ & $\alpha$ $\uparrow$ & $\beta$ $\uparrow$ & $\alpha$ $\uparrow$ & $\beta$ $\uparrow$ & $\alpha$ $\uparrow$ & $\beta$ $\uparrow$ & $\alpha$ $\uparrow$ & $\beta$ $\uparrow$ & $\alpha$ $\uparrow$ & $\beta$ $\uparrow$ \\
\hline
CTGAN [1] & 77.74 & 30.80 & 62.08 & 18.22 & 76.97 & 31.80 & 86.90 & 11.75 & 96.27 & 34.80 & 96.96 & 24.97 & 79.89 & 9.42 \\
TVAE [1] & 98.17 & 38.87 & 85.57 & 23.13 & 58.19 & 19.78 & 86.19 & 32.44 & 97.20 & 28.45 & 86.41 & 29.66 & 19.24 & 4.92 \\
GOGGLE [1] & 50.68 & 8.80 & 68.89 & 14.38 & 86.95 & 9.79 & 90.88 & 9.88 & 88.81 & 19.87 & 86.41 & 2.03 & 23.09 & 3.74 \\
GReaT [1] & 55.79 & 49.12 & 85.90 & 42.04 & 78.88 & 44.90 & 85.46 & 34.91 & 98.32 & 43.34 & OOM & OOM & OOM & OOM \\
STaSy [1] & 82.87 & 29.21 & 90.48 & 39.31 & 89.65 & 37.24 & 86.56 & \textbf{53.97} & 89.16 & 54.79 & 94.76 & 39.42 & OOM & OOM \\
CoDi [1] & 77.58 & 9.20 & 82.38 & 19.94 & 94.95 & 20.82 & 85.01 & 50.56 & 98.13 & 52.19 & 87.15 & 34.40 & 64.80 & 2.70 \\
TabDDPM [1] & 96.36 & 47.05 & 97.59 & 47.83 & 88.55 & 47.79 & 98.59 & 48.46 & 97.93 & 56.92 & 0.00 & 0.00 & 28.35 & 0.03 \\
TabSyn [1] & 99.39 & 47.92 & 98.65 & 46.45 & 98.36 & 49.10 & 99.42 & 48.03 & 97.51 & 59.15 & 95.05 & 43.01 & 96.61 & 33.72 \\
TabDiff [1] & 99.02 & \textbf{51.64} & 98.49 & 51.09 & 99.11 & 49.75 & 99.47 & 48.01 & 98.06 & 59.63 & 97.36 & 42.10 & 95.69 & 41.74 \\
TabbyFlow [2] & 99.43 & 48.13 & 99.31 & 48.34 & 98.96 & 49.15 & 98.27 & 46.71 & 98.93 & 56.12 & 97.22 & \textbf{47.62} & -- & -- \\
CausalDiffTab [3] & 99.03 & 51.31 & 98.57 & \textbf{51.45} & \textbf{99.42} & 49.43 & 99.40 & 48.34 & 97.80 & 59.55 & 95.20 & 41.31 & -- & -- \\
TabPC [4] & 99.61 & 49.95 & 99.50 & 44.90 & 99.17 & \textbf{50.03} & 99.48 & 50.47 & 99.51 & 57.31 & 98.24 & 34.75 & \textbf{99.53} & \textbf{45.14} \\
TabKDE [5] & 94.46 & 48.54 & 94.45 & 43.05 & 92.18 & 47.22 & 98.98 & 48.80 & 97.47 & 54.39 & 97.48 & 17.82 & -- & -- \\
\hline
BREED (ours) & \textbf{99.67} & 50.73 & \textbf{99.57} & 49.96 & 98.93 & 48.33 & \textbf{99.60} & 50.73 & \textbf{99.53} & \textbf{59.93} & \textbf{99.56} & 43.01 & -- & -- \\
\hline
\multicolumn{15}{c}{}\\[-5pt]
\hline
Method & \multicolumn{2}{c|}{DCR} & \multicolumn{2}{c|}{DCR} & \multicolumn{2}{c|}{DCR} & \multicolumn{2}{c|}{DCR} & \multicolumn{2}{c|}{DCR} & \multicolumn{2}{c|}{DCR} & \multicolumn{2}{c}{DCR} \\
\hline
STaSy [1] & \multicolumn{2}{c|}{50.33} & \multicolumn{2}{c|}{\textbf{50.23}} & \multicolumn{2}{c|}{51.53} & \multicolumn{2}{c|}{--} & \multicolumn{2}{c|}{50.59} & \multicolumn{2}{c|}{\textbf{50.59}} & \multicolumn{2}{c}{OOM} \\
CoDi [1] & \multicolumn{2}{c|}{\textbf{49.92}} & \multicolumn{2}{c|}{51.82} & \multicolumn{2}{c|}{51.06} & \multicolumn{2}{c|}{--} & \multicolumn{2}{c|}{50.87} & \multicolumn{2}{c|}{50.79} & \multicolumn{2}{c}{51.12} \\
TabDDPM [1] & \multicolumn{2}{c|}{51.14} & \multicolumn{2}{c|}{52.15} & \multicolumn{2}{c|}{63.23} & \multicolumn{2}{c|}{--} & \multicolumn{2}{c|}{80.11} & \multicolumn{2}{c|}{79.31} & \multicolumn{2}{c}{37.76} \\
TabSyn [1] & \multicolumn{2}{c|}{50.94} & \multicolumn{2}{c|}{51.20} & \multicolumn{2}{c|}{52.90} & \multicolumn{2}{c|}{--} & \multicolumn{2}{c|}{\textbf{50.37}} & \multicolumn{2}{c|}{50.85} & \multicolumn{2}{c}{50.62} \\
TabDiff [1] & \multicolumn{2}{c|}{50.10} & \multicolumn{2}{c|}{51.11} & \multicolumn{2}{c|}{50.24} & \multicolumn{2}{c|}{--} & \multicolumn{2}{c|}{50.50} & \multicolumn{2}{c|}{51.04} & \multicolumn{2}{c}{\textbf{50.43}} \\
TabbyFlow [2] & \multicolumn{2}{c|}{50.32} & \multicolumn{2}{c|}{50.82} & \multicolumn{2}{c|}{\textbf{50.17}} & \multicolumn{2}{c|}{--} & \multicolumn{2}{c|}{50.94} & \multicolumn{2}{c|}{50.83} & \multicolumn{2}{c}{--} \\
CausalDiffTab [3] & \multicolumn{2}{c|}{54.47} & \multicolumn{2}{c|}{56.29} & \multicolumn{2}{c|}{50.77} & \multicolumn{2}{c|}{--} & \multicolumn{2}{c|}{53.58} & \multicolumn{2}{c|}{54.04} & \multicolumn{2}{c}{--} \\
\hline
BREED (ours) & \multicolumn{2}{c|}{54.05} & \multicolumn{2}{c|}{54.12} & \multicolumn{2}{c|}{51.98} & \multicolumn{2}{c|}{--} & \multicolumn{2}{c|}{55.58} & \multicolumn{2}{c|}{51.37} & \multicolumn{2}{c}{--} \\
\hline
\end{tabular}
}
\end{table}

\subsection{Distance to Training Rows}
\label{app:dcr}

\Cref{tab:dcr} gives the DCR of our own runs on the DCR splits of the benchmark: the share of generated rows that lie closer to the training half of a table than to a held-out half, 50 for unseen real rows. BREED stays between 51.4 and 59.0, in the range of the other generators. TabDDPM places 63 to 98\% of its rows next to a training row, so its high MLE on Magic, Beijing and News comes with rows that copy the training data.

\begin{table}[H]
\caption{DCR (\%, 50 is ideal) of our runs on the DCR splits, means over 5 samplings.}
\label{tab:dcr}
\centering\scriptsize\setlength{\tabcolsep}{4pt}\renewcommand{\arraystretch}{1.1}
\begin{tabular}{l|c|c|c|c|c|c|c}
\hline
Method & Adult & Default & Shoppers & Magic & Beijing & News & Diabetes \\
\hline
TabDDPM & 88.1 & 84.3 & 98.2 & 87.1 & 94.6 & 78.3 & 63.3 \\
TabSyn & 51.3 & 50.7 & 52.0 & 52.1 & 52.3 & 50.9 & 50.8 \\
TabDiff & 54.7 & 56.0 & 50.4 & 52.5 & 54.3 & 54.7 & 54.4 \\
TabDLM & 50.5 & 50.3 & 50.9 & 49.8 & 51.1 & 50.6 & 50.9 \\
TabPC & 53.8 & 52.6 & 51.8 & 58.6 & 53.4 & 50.5 & 51.6 \\
TabKDE & 62.8 & 62.9 & 58.6 & 63.4 & 54.3 & 55.4 & 55.8 \\
\hline
BREED (ours) & 54.0 & 54.1 & 52.0 & 59.0 & 55.6 & 51.4 & 51.8 \\
\hline
\end{tabular}

\end{table}

\subsection{Variants of BREED}
\label{app:var}

\begin{figure}[!htb]
\centering
\includegraphics[width=0.85\textwidth]{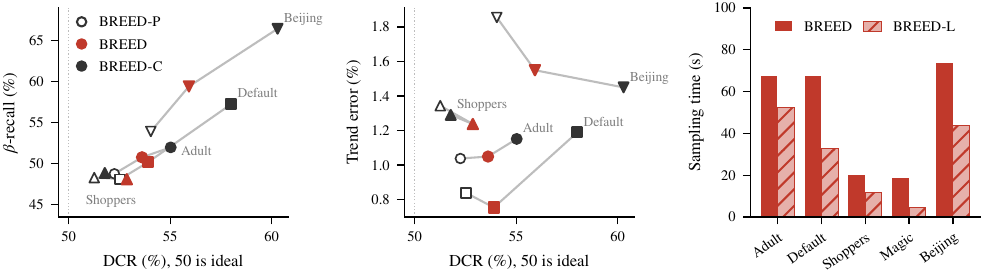}
\caption{Kin distance trades coverage for distance to the training rows. Each path joins BREED-P, BREED and BREED-C on one table (marker shape). Left: $\beta$-recall against DCR. Middle: trend error against DCR. Right: sampling time of BREED and BREED-L.}
\label{fig:var}
\end{figure}

One setting of BREED decides how closely related the mates of a lineage are: the smallest number of training rows in a leaf of the mate forest. \Cref{tab:var,fig:var} move this setting and two others, one at a time, and give four variants for four uses of generated data. \emph{BREED-C} (close kin) lets a leaf hold a single row; coverage rises, with $\beta$-recall going from 50.2 to 57.3 on Default and from 59.4 to 66.5 on Beijing, and generated rows lie closer to training rows. \emph{BREED-P} (distant kin) asks for at least 100 rows per leaf and moves DCR toward 50 on every table while the trend error stays close to that of BREED. \emph{BREED-U} doubles the selection pressure of the tournament for a categorical target and raises the AUC of the downstream model on Default from 0.765 to 0.777. \emph{BREED-L} keeps two siblings per tournament instead of sixteen and samples up to four times faster at nearly the same scores.

\begin{table}[!htb]
\caption{Variants of BREED; one sampling per cell, official evaluation code. BREED-U: selection pressure 2 on the target gene. BREED-L: 2 siblings. BREED-P: at least 100 rows per leaf of the mate forest. BREED-C: 1 row per leaf. Time: one sampling, in seconds on two CPU cores. --: not evaluated.}
\label{tab:var}
\centering\scriptsize\setlength{\tabcolsep}{4pt}\renewcommand{\arraystretch}{1.1}
\resizebox{0.8\textwidth}{!}{\begin{tabular}{l|cc|cc|cc|cc|cc}
\hline
 & \multicolumn{2}{c|}{Adult} & \multicolumn{2}{c|}{Default} & \multicolumn{2}{c|}{Shoppers} & \multicolumn{2}{c|}{Magic} & \multicolumn{2}{c}{Beijing} \\
\hline
Variant & Trend $\downarrow$ & MLE $\uparrow$ & Trend $\downarrow$ & MLE $\uparrow$ & Trend $\downarrow$ & MLE $\uparrow$ & Trend $\downarrow$ & MLE $\uparrow$ & Trend $\downarrow$ & MLE $\downarrow$ \\
\hline
BREED & 1.05 & 0.919 & 0.75 & 0.765 & 1.24 & 0.911 & 0.50 & 0.937 & 1.55 & 0.510 \\
\hline
BREED-U & 1.08 & 0.919 & 0.84 & 0.777 & 1.24 & 0.915 & 0.58 & 0.940 & 1.55 & 0.514 \\
BREED-L & 1.06 & 0.918 & 0.87 & 0.767 & 1.27 & 0.921 & 0.38 & 0.936 & 1.56 & 0.511 \\
BREED-P & 1.04 & 0.921 & 0.84 & 0.760 & 1.34 & 0.913 & 0.52 & 0.934 & 1.86 & 0.579 \\
BREED-C & 1.15 & 0.902 & 1.19 & 0.766 & 1.29 & 0.905 & 1.07 & 0.932 & 1.45 & 0.479 \\
\hline
\multicolumn{11}{c}{}\\[-5pt]
\hline
Variant & $\alpha$ $\uparrow$ & $\beta$ $\uparrow$ & $\alpha$ $\uparrow$ & $\beta$ $\uparrow$ & $\alpha$ $\uparrow$ & $\beta$ $\uparrow$ & $\alpha$ $\uparrow$ & $\beta$ $\uparrow$ & $\alpha$ $\uparrow$ & $\beta$ $\uparrow$ \\
\hline
BREED & 99.5 & 50.8 & 99.7 & 50.2 & 99.2 & 48.1 & 99.7 & 50.9 & 99.5 & 59.4 \\
\hline
BREED-U & 99.3 & 50.6 & 99.1 & 49.7 & 99.2 & 48.4 & 99.2 & 50.9 & 99.5 & 59.4 \\
BREED-L & 99.6 & 50.5 & 99.7 & 49.6 & 99.2 & 48.9 & 99.6 & 50.0 & 99.6 & 59.4 \\
BREED-P & 99.6 & 48.8 & 99.7 & 48.1 & 98.7 & 48.3 & 99.5 & 46.8 & 99.3 & 53.9 \\
BREED-C & 99.6 & 52.0 & 99.6 & 57.3 & 99.4 & 48.9 & 99.1 & 59.6 & 99.6 & 66.5 \\
\hline
\multicolumn{11}{c}{}\\[-5pt]
\hline
Variant & DCR & Time (s) & DCR & Time (s) & DCR & Time (s) & DCR & Time (s) & DCR & Time (s) \\
\hline
BREED & 53.6 & 67 & 53.9 & 67 & 52.9 & 20 & -- & 19 & 55.9 & 74 \\
\hline
BREED-U & 53.9 & 65 & 54.3 & 60 & 52.9 & 20 & -- & 18 & 55.9 & 64 \\
BREED-L & 54.0 & 53 & 54.3 & 33 & 51.4 & 12 & -- & 5 & 55.4 & 44 \\
BREED-P & 52.3 & 67 & 52.5 & 66 & 51.3 & 23 & -- & 19 & 54.0 & 71 \\
BREED-C & 55.0 & 70 & 58.0 & 66 & 51.8 & 23 & -- & 20 & 60.3 & 64 \\
\hline
\end{tabular}
}
\end{table}

\subsection{A Variant for Time Series}
\label{app:ts}
\begin{table}[!b]
\centering\small\setlength{\tabcolsep}{4pt}
\caption{Time-series generation, windows of 24 steps. Disc.: discriminative score, Pred.: predictive score. Baseline rows are the numbers published in \citet{timemar2026}.}
\label{tab:ts}
\begin{tabular}{l|cc|cc|cc|cc|cc}
\hline
 & \multicolumn{2}{c|}{Sines} & \multicolumn{2}{c|}{Stocks} & \multicolumn{2}{c|}{ETTh} & \multicolumn{2}{c|}{MuJoCo} & \multicolumn{2}{c}{Energy} \\
\hline
Method & Disc.\,$\downarrow$ & Pred.\,$\downarrow$ & Disc.\,$\downarrow$ & Pred.\,$\downarrow$ & Disc.\,$\downarrow$ & Pred.\,$\downarrow$ & Disc.\,$\downarrow$ & Pred.\,$\downarrow$ & Disc.\,$\downarrow$ & Pred.\,$\downarrow$ \\
\hline
TimeGAN & 0.011 & \textbf{0.093} & 0.102 & 0.038 & 0.114 & 0.124 & 0.238 & 0.025 & 0.236 & 0.273 \\
Diffusion-TS & 0.006 & \textbf{0.093} & 0.067 & \textbf{0.036} & 0.061 & 0.119 & 0.008 & \textbf{0.007} & 0.122 & 0.250 \\
TimeMAR-L & \textbf{0.003} & \textbf{0.093} & \textbf{0.005} & 0.037 & \textbf{0.003} & \textbf{0.118} & \textbf{0.006} & \textbf{0.007} & \textbf{0.003} & \textbf{0.249} \\
\hline
BREED-TS & 0.005 & \textbf{0.093} & \textbf{0.005} & 0.037 & 0.005 & 0.122 & \textbf{0.006} & 0.008 & 0.007 & 0.251 \\
\hline
\end{tabular}

\end{table}
We were curious whether the same recipe survives outside the flat table, so we tried it on tables whose rows are ordered in time. BREED-TS keeps every part of BREED: lineages grow gene by gene, candidates come from kin found by a bagged forest, and a critic fit once on real data picks the survivor of each tournament. Only the gene changes. A gene is now a stretch of a few consecutive steps of a group of linked features, where two features are linked when their step-to-step changes correlate. A lineage inherits such a stretch from kin as changes placed on its own last value, so the series stays continuous, and a kin may never hand a lineage the true continuation of the stretch it came from.

The window is grown from coarse to fine. A skeleton of every eighth step is grown first, and one tournament among whole candidate skeletons decides the long-range course. The steps in between are then filled by placing a kin's detail on the lineage's own skeleton, again with one tournament per group and one across groups. A group sees the full course of the features it is linked to, which keeps features in step with each other.

We follow the protocol of TimeGAN~\citep{yoon2019timegan} and Diffusion-TS~\citep{yuan2024diffusionts}: windows of 24 steps, the discriminative score (how far a recurrent classifier gets above chance at telling real from generated windows) and the predictive score (error of a recurrent predictor trained on generated windows and tested on real ones), with as many generated windows as real ones. Table~\ref{tab:ts} shows that BREED-TS sits within 0.004 of the strongest published model on every table, with one configuration for all tables and a fit that takes from 14 seconds to about 8 minutes on four CPU cores. Generated windows are as far from their nearest real window as real windows are from each other.

\subsection{Ablation on All Tables}
\label{app:abl}

\Cref{tab:ablall} repeats the ablation of \cref{tab:abl} on every table. The critic matters most: without it trend error grows on all seven tables, up to eight times on Default. The rank projection matters most on Default and Magic, and the two losses agree.

\begin{table}[!htb]
\caption{Trend error (\%) / MLE when one part of BREED is removed; means over 3 samplings (Diabetes: one). --: not applicable (Beijing and News have a numerical target, so no target classifier).}
\label{tab:ablall}
\centering\small\setlength{\tabcolsep}{5pt}
\begin{tabular}{l|c|c|c|c|c|c|c}
\hline
 & Adult & Default & Shoppers & Magic & Beijing & News & Diabetes\\
\hline
BREED & 1.08 / 0.917 & 0.81 / 0.766 & 1.23 / 0.917 & 0.41 / 0.935 & 1.57 / 0.516 & 0.71 / 0.814 & 1.53 / 0.683 \\
\hline
no critic (random sibling) & 5.71 / 0.914 & 6.67 / 0.763 & 2.68 / 0.919 & 0.46 / 0.938 & 3.11 / 0.537 & 1.21 / 0.823 & 2.29 / 0.683 \\
no rank projection & 1.29 / 0.921 & 7.90 / 0.767 & 1.66 / 0.918 & 1.68 / 0.936 & 1.81 / 0.515 & 1.17 / 0.813 & 1.59 / 0.686 \\
no target classifier & 1.06 / 0.911 & 0.81 / 0.762 & 1.26 / 0.916 & 0.44 / 0.924 & -- & -- & 1.53 / 0.655 \\
binary loss & 1.05 / 0.916 & 0.81 / 0.769 & 1.26 / 0.920 & 0.41 / 0.935 & 1.56 / 0.518 & 0.74 / 0.815 & 1.52 / 0.683 \\
\hline
\end{tabular}
\end{table}

\subsection{Sensitivity to Settings}
\label{app:sens}

BREED has few settings and none of them is delicate (\cref{tab:sens}). Two siblings per tournament already give nearly the scores of sixteen, larger kin groups help the trend error slightly, and neither the column order nor the seed of the fit changes the scores in any noticeable way.

\begin{table}[!htb]
\caption{Sensitivity of BREED; means over Adult, Default, Shoppers and Magic, 3 samplings each. $R$: siblings per tournament; $G$: size of a kin group in the critic's loss. Time: fit plus one sampling, in seconds.}
\label{tab:sens}
\centering\small\setlength{\tabcolsep}{6pt}
\begin{tabular}{l|c|c|c|c}
\hline
Setting & Shape $\downarrow$ & Trend $\downarrow$ & MLE (AUC) $\uparrow$ & Time (s)\\
\hline
$R=2$ & 0.18 & 0.91 & 0.883 & 15 \\
$R=4$ & 0.16 & 0.90 & 0.884 & 15 \\
$R=8$ & 0.16 & 0.88 & 0.884 & 18 \\
$R=16$ (default) & 0.16 & 0.88 & 0.884 & 24 \\
$R=32$ & 0.16 & 0.89 & 0.882 & 31 \\
\hline
$G=2$ & 0.15 & 0.95 & 0.881 & 24 \\
$G=3$ (default) & 0.16 & 0.88 & 0.884 & 24 \\
$G=5$ & 0.16 & 0.86 & 0.883 & 23 \\
\hline
random column order ($\times3$) & 0.14 & 0.92 & 0.879 & -- \\
other fit seeds ($\times2$) & 0.16 & 0.91 & 0.883 & 23 \\
\hline
\end{tabular}
\end{table}

\section{Analyses of BREED}
\label{app:ana}
\begin{figure}[!htb]
\centering
\includegraphics[width=\textwidth]{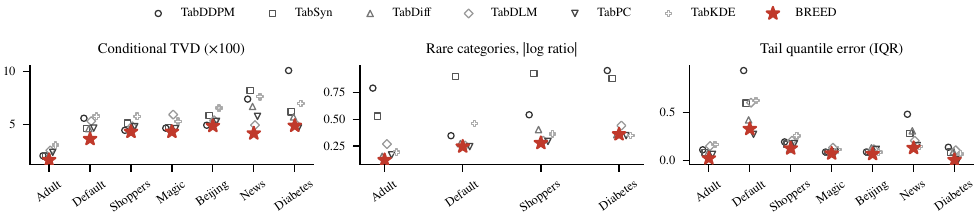}
\caption{Finer views of fidelity per table, one sampling per method, against the held-out real rows (lower is better); the measures are those of \cref{tab:fine}.}
\label{fig:fine}
\end{figure}

The analyses below use one fit and one full-size sampling per table, and \cref{fig:fine} breaks the finer views of \cref{tab:fine} down by table. The measures of \cref{tab:fine} are computed against the held-out real rows. Cond.\ is the total variation ($\times100$) of a numerical column within the two largest groups of a categorical one. Rare is the mean absolute log ratio of synthetic to real frequency over categories rarer than 1\% (Adult, Default, Shoppers, Diabetes). Tails is the error of the 1, 5, 95 and 99\% quantiles in units of the interquartile range. PCA is the total variation ($\times100$) of densities on a $30\times30$ grid of the first two principal components. Copies is the share of rows identical to a training row. Detect is the ROC-AUC (\%, 50 is ideal) of XGBoost telling up to 5000 generated rows from as many held-out rows, trained on 70\% of them and tested on the rest; it is a stronger detector than the logistic C2ST of the benchmark. The reference row uses the training rows, and for Copies the held-out rows. In \cref{tab:lineage}, Genes counts the numerical genes that have a donor, Distinct is the mean share of distinct donors among them, Largest the mean share given by the largest donor, Over half the share of rows that take more than half of their genes from one donor, Used the share of training rows that donate, and Gini the Gini coefficient of the number of genes that each training row gives to the generated rows.

\subsection{Association Matrices}
\label{app:assoc}
\begin{figure}[!htb]
\centering
\includegraphics[width=0.75\textwidth]{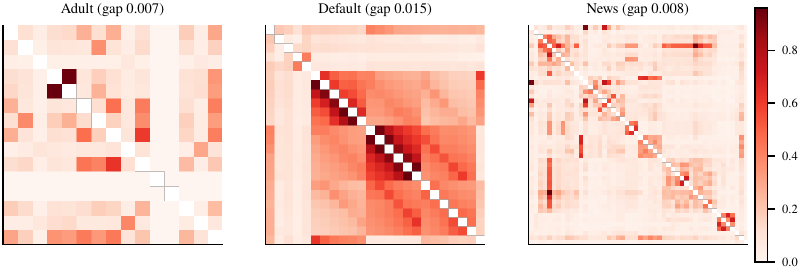}
\caption{Cram\'er's V between all pairs of columns (numbers in 10 quantile bins): real rows below the diagonal, BREED above it; the title gives the mean absolute gap.}
\label{fig:assoc}
\end{figure}

The full matrix of pairwise associations is reproduced to within 0.007 to 0.015 in mean absolute difference (\cref{fig:assoc}), on the wide News table as well as on the mixed Adult and Default tables, so no block of columns is left uncorrelated.

\subsection{The Joint in Two Dimensions}
\label{app:pca}
\begin{figure}[!htb]
\centering
\includegraphics[width=0.45\textwidth]{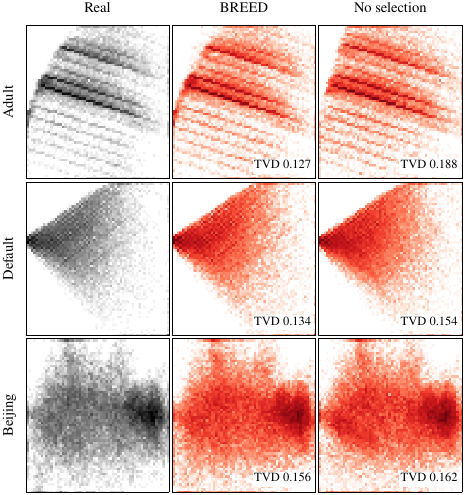}
\caption{Density of real rows, BREED rows and BREED rows without selection on the first two principal components of the numerical columns ($60\times60$ grid, log scale); the number is the total variation distance to the real grid.}
\label{fig:pca}
\end{figure}

Projected on the first two principal components of the numerical columns, BREED reproduces the stripes and wedges of the real tables (\cref{fig:pca}), and it is closer to them than the same mates without selection on all three tables (total variation 0.127 against 0.188 on Adult).

\subsection{Genealogy of a Row}
\label{app:lineage}
A BREED row is a mosaic, not a perturbed copy (\cref{tab:lineage} in \cref{sec:exp}). Every numerical gene is inherited from the mate that wins its tournament; we trace these donors. On average 94 to 99\% of a row's donated genes come from different training rows, at most one row in a thousand takes more than half of its genes from a single donor, and nearly every training row donates, with Gini coefficients of 0.09 to 0.25 for the number of genes it gives.

\subsection{Distances to Real Rows}
\label{app:dist}
\begin{figure}[!htb]
\centering
\includegraphics[width=0.6\textwidth]{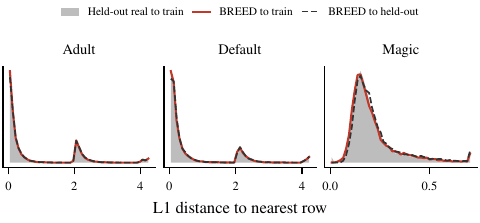}
\caption{L1 distance to the nearest row: BREED rows and held-out real rows lie equally far from the training rows.}
\label{fig:dist}
\end{figure}
The distance from a BREED row to its nearest training row has the same distribution as the distance from a held-out real row (\cref{fig:dist}, \cref{tab:adist}): the curves overlap, medians differ by at most 0.011, and at most 0.13\% of BREED rows repeat any training row exactly, column for column.

\begin{table}[!htb]
\caption{Share of BREED rows closer to a training row than to a held-out row (DCR, ideal 50\%), exact copies of training rows, and median distances to the nearest training row.}
\label{tab:adist}
\centering\small
\begin{tabular}{l|c|c|c|c}
\hline
Table & DCR (\%) & Exact copies (\%) & Median, BREED & Median, held-out \\
\hline
Adult & 53.6 & 0.01 & 0.163 & 0.152 \\
Default & 53.9 & 0.13 & 0.177 & 0.172 \\
Magic & 59.1 & 0.00 & 0.177 & 0.178 \\
\hline
\end{tabular}

\end{table}

\subsection{Rare Categories}
\label{app:rare}
Rare categories survive (\cref{fig:genes}, right). Over the 326 categories of Adult, Default, Shoppers and Beijing the frequencies of real and synthetic rows agree with a correlation of 0.998 on a log scale; the 110 categories rarer than 1\% are kept with a median relative error of 11\%, only three categories with fewer than 4 training rows in $10^5$ never appear, and no unseen category is ever produced.

\subsection{Cost Scaling}
\label{app:cost}
\begin{figure}[!htb]
\centering
\includegraphics[width=0.6\textwidth]{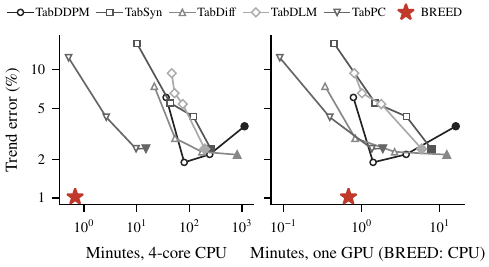}
\caption{Mean trend error over Adult, Default, Shoppers, Magic and Beijing against the time to the first synthetic table (training and one sampling); each GPU baseline is trained for 1, 5, 20 and 100\% (filled marker) of its official length. Left: on the 4-core CPU that runs BREED, baseline times from per-step costs measured there. Right: baselines on one RTX 5060 Ti, BREED on the CPU.}
\label{fig:compute}
\end{figure}

\begin{table}[!htb]
\caption{Wall-clock seconds of BREED on the 4-core cloud CPU (Xeon) and on an Apple M4 machine with 10 cores (M4): the one-time fit of all trees and one sampling of a full-size table.}
\label{tab:time}
\centering\footnotesize
\setlength{\tabcolsep}{3pt}
\begin{tabular}{l|c|c|c|c|c|c|c}
\hline
 & Adult & Default & Shoppers & Magic & Beijing & News & Diabetes \\
\hline
Rows (thousands) & 32.6 & 27.0 & 11.1 & 17.1 & 37.6 & 35.7 & 61.1 \\
Columns & 15 & 24 & 18 & 11 & 12 & 48 & 37 \\
\hline
Fit, once (s), Xeon & 11 & 23 & 8 & 11 & 14 & 112 & 52 \\
One sampling (s), Xeon & 37 & 36 & 13 & 12 & 38 & 109 & 102 \\
\hline
Fit, once (s), M4 & 5.1 & 8.6 & 3.7 & 4.3 & 6.4 & 36.1 & 20.3 \\
One sampling (s), M4 & 12.9 & 14.5 & 5.8 & 5.1 & 15.5 & 46.9 & 49.4 \\
\hline
\end{tabular}

\end{table}

\begin{figure}[!htb]
\centering
\includegraphics[width=0.6\textwidth]{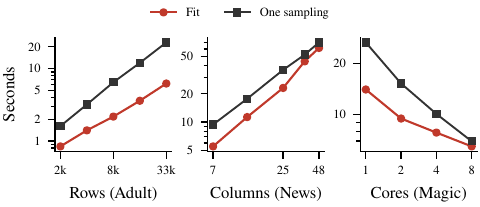}
\caption{Wall-clock seconds of the fit and of one sampling against training rows (Adult, subsamples), columns (prefixes of News) and CPU cores (Magic).}
\label{fig:cost}
\end{figure}

A sampling grows linearly with the number of rows and of columns (\cref{fig:cost}), as each gene is one tournament per row with trees of fixed size. The fit grows more slowly than the rows, since tree fitting works on histograms, and a little faster than the columns, since later genes condition on longer prefixes. Genes are fitted and sampled in parallel, so eight cores cut the sampling time by 3.8 and the fit by 2.2. Times in this subsection were measured on an Apple M4 machine.

\end{document}